%% file: main.tex
\pdfoutput=1
\documentclass[10pt,twocolumn,letterpaper]{article}

\usepackage[pagenumbers]{cvpr}

\input{preamble}

\definecolor{cvprblue}{rgb}{0.21,0.49,0.74}
\usepackage[pagebackref,breaklinks,colorlinks,allcolors=cvprblue]{hyperref}
\hypersetup{
  pdftitle={HouseBench: Would You Live in a Generated Floor Plan?},
  pdfauthor={Yuxin Yang, Sizhong Qin, Wenjun Zhuang, Qing Cai, Wenjie Liao, Xinzheng Lu},
}

\input{macros}
\input{tables/metric_survey_stats}
\input{tables/dataset_stats}
\input{tables/validation_stats}
\input{tables/benchmark_stats}

\makeatletter
\newcommand\blfootnote[1]{%
  \begingroup
  \def\@thefnmark{}%
  \H@@footnotetext{\normalfont #1}%
  \endgroup
}
\makeatother

\title{HouseBench: Would You Live in a Generated Floor Plan?}

\author{%
Yuxin Yang$^{1*}$ \quad
Sizhong Qin$^{1*}$ \quad
Wenjun Zhuang$^{1}$ \quad
Qing Cai$^{1,2}$ \quad
Wenjie Liao$^{3}$ \quad
Xinzheng Lu$^{1}$\\[4pt]
$^{1}$Tsinghua University \qquad
$^{2}$Beijing Institute of Architectural Design Co., Ltd.\\
$^{3}$Southwest Jiaotong University\\[4pt]
{\small \url{https://github.com/floorplan-benchmark/HouseBench_PlanGrader}}
}

\begin{document}
\twocolumn[{%
\renewcommand\twocolumn[1][]{#1}%
\maketitle
\vspace{-14pt}
\centering
\includegraphics[width=\linewidth]{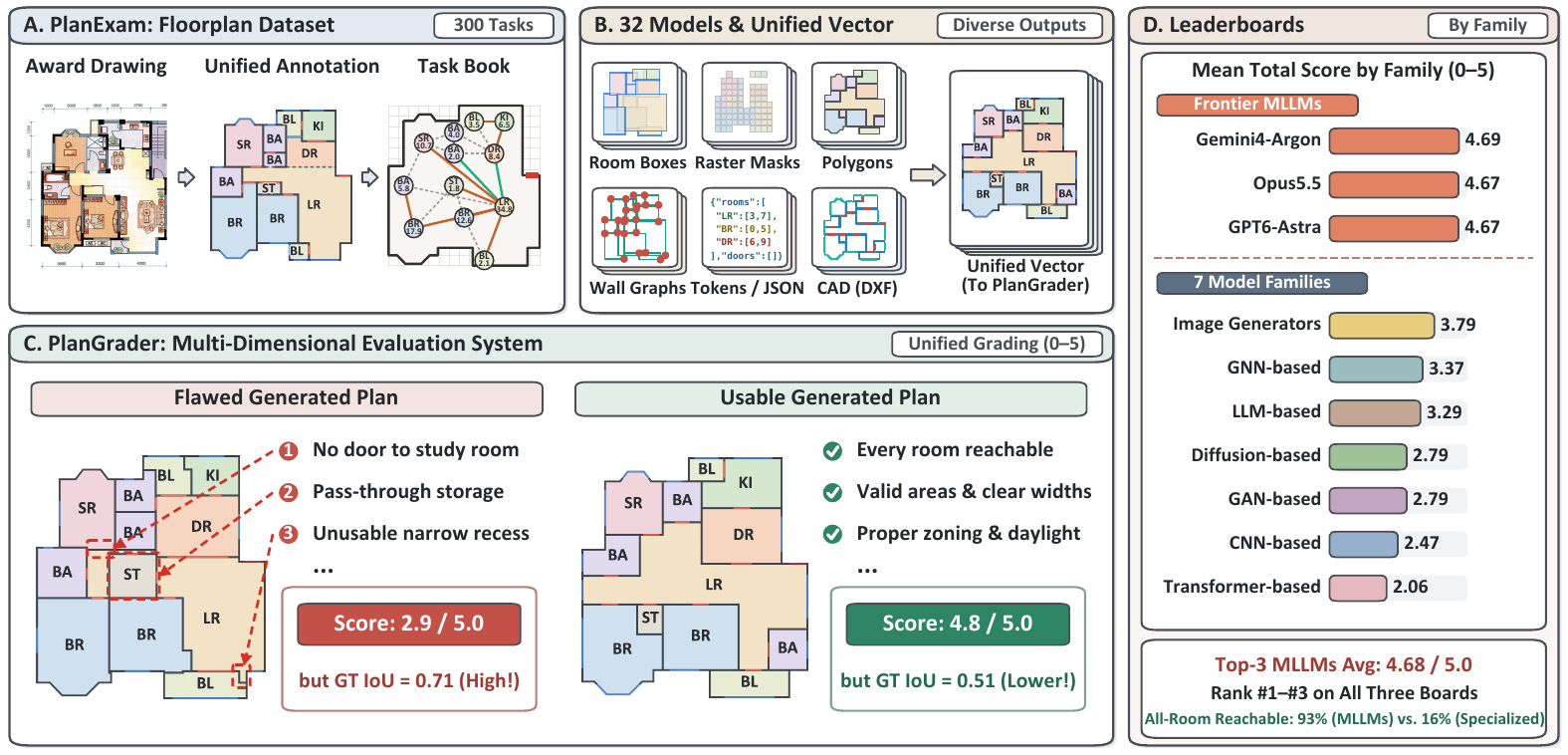}
\captionof{figure}{\textbf{Overview of \housebench.} (A) \bench turns dwellings from award-winning projects into task books with hidden GT. (B) Native model outputs are converted into one vector format. (C) \evalsys scores five dimensions and explains each deduction; the flawed plan is closer to the GT (IoU \benchTeaserIoUA) yet scores \benchTeaserA, the usable one \benchTeaserB. (D) Mean total score by method category.}
\label{fig:teaser}
\vspace{8pt}
}]

\raggedbottom
\setlength{\parskip}{0pt}

\input{sec/abstract}
\input{sec/intro}
\input{sec/related}
\input{sec/exam}
\input{sec/grader}
\input{sec/benchmark}
\input{sec/insights}
\input{sec/conclusion}

\phantomsection\pdfbookmark[1]{Acknowledgements}{acknowledgements}
\section*{Acknowledgements}
This work was supported by the Sichuan Province Science and Technology Achievement Transfer and Transformation Demonstration Project (Grant No. 2025ZHRG0002), the National Natural Science Foundation of China (525B2130), and the Tsinghua University Initiative Scientific Research Program (2025Z03KYY001).

\phantomsection\pdfbookmark[1]{LLM Usage Statement}{llm-usage}
\section*{LLM Usage Statement}
In our experiments, multimodal large language models and image generation models are evaluated as benchmarked floor-plan generators (\cref{sec:benchmark}), and MLLMs are used as the defect-level reviewer within \evalsys (\cref{sec:grader}). OpenAI GPT and Claude also assisted with experimental code and manuscript editing.

\phantomsection\pdfbookmark[1]{References}{references}
\flushbottom
\setlength{\parskip}{0pt plus 1pt}
{
    \small
    \bibliographystyle{ieeenat_fullname}
    \bibliography{refs}
}

\clearpage
\phantomsection\pdfbookmark[1]{Supplementary Material}{supplementary}
\input{sec/suppl}

\end{document}

%% file: preamble.tex
\usepackage{multirow}
\usepackage{framed}

%% file: macros.tex
\newcommand{\housebench}{HouseBench\xspace}
\newcommand{\bench}{PlanExam\xspace}
\newcommand{\evalsys}{PlanGrader\xspace}

\newcommand{\dimgt}{GT Fidelity\xspace}
\newcommand{\dimreq}{Requirement Satisfaction\xspace}
\newcommand{\dimroom}{Room Rationality\xspace}
\newcommand{\dimorg}{Functional Organization\xspace}
\newcommand{\dimcirc}{Circulation\xspace}
\newcommand{\dimenv}{Daylight \& Ventilation\xspace}

\newcommand{\cmark}{\checkmark}

\makeatletter
\newcommand{\prompt@frame}[3]{%
  {\color{black!40}\fboxsep=\z@\CustomFBox{}{}{#1}{#2}{0.4pt}{0.4pt}{\fboxsep=3.5pt\colorbox{black!4}{\normalcolor #3}}}%
}
\newenvironment{promptbox}[1]{%
  \def\FrameCommand{\prompt@frame{0.4pt}{0.4pt}}%
  \def\FirstFrameCommand{\prompt@frame{0.4pt}{\z@}}%
  \def\MidFrameCommand{\prompt@frame{\z@}{\z@}}%
  \def\LastFrameCommand{\prompt@frame{\z@}{0.4pt}}%
  \setlength{\OuterFrameSep}{2.5pt}%
  \MakeFramed{\advance\hsize-\width \@totalleftmargin\z@ \linewidth\hsize \@setminipage \@ifundefined{nolinenumbers}{}{\nolinenumbers}}%
  \if\relax\detokenize{#1}\relax\else\textbf{#1}\par\fi
  \footnotesize\ttfamily\setlength{\parindent}{\z@}\setlength{\parskip}{\z@}\clubpenalty=\z@\widowpenalty=\z@\obeylines
}{\par\unskip\@minipagefalse\endMakeFramed}
\makeatother

%% file: tables/metric_survey_stats.tex
\newcommand{\surveyN}{55\xspace}
\newcommand{\surveyModels}{55\xspace}
\newcommand{\surveyResemblance}{48\xspace}
\newcommand{\surveyHuman}{31\xspace}
\newcommand{\surveyRplan}{43\xspace}

%% file: tables/dataset_stats.tex
\newcommand{\dataNonOrth}{32\%\xspace}
\newcommand{\dataOrth}{68\%\xspace}
\newcommand{\dataHighBench}{65\%\xspace}
\newcommand{\dataHighRplan}{4\%\xspace}

%% file: tables/validation_stats.tex
\newcommand{\valArchitects}{15\xspace}
\newcommand{\valNonArchitects}{39\xspace}
\newcommand{\valVotes}{3{,}163\xspace}
\newcommand{\valConsPairs}{573\xspace}
\newcommand{\valConsShare}{77\%\xspace}
\newcommand{\valAmbPairs}{175\xspace}
\newcommand{\valHumanPairwise}{66.6\%\xspace}
\newcommand{\valPgSol}{87.2\%\xspace}
\newcommand{\valPgDs}{85.5\%\xspace}
\newcommand{\valDone}{67.7\%\xspace}
\newcommand{\valDoneTau}{0.43\xspace}
\newcommand{\valPgSolTau}{0.90\xspace}
\newcommand{\valObj}{84.6\%\xspace}
\newcommand{\valRev}{81.2\%\xspace}
\newcommand{\valWoRoom}{83.9\%\xspace}
\newcommand{\valGapAcc}{93.7\%\xspace}
\newcommand{\valDirectDs}{74.3\%\xspace}

%% file: tables/benchmark_stats.tex
\newcommand{\benchEntries}{55\xspace}
\newcommand{\benchModels}{32\xspace}
\newcommand{\benchGenerators}{26\xspace}
\newcommand{\benchMllms}{4\xspace}
\newcommand{\benchImagegens}{2\xspace}
\newcommand{\benchRepro}{9\xspace}
\newcommand{\benchOutLarge}{72\%\xspace}
\newcommand{\benchRatObjMllm}{4.59\xspace}
\newcommand{\benchRatObjFp}{2.89\xspace}
\newcommand{\benchOkFp}{16\%\xspace}
\newcommand{\benchOkMllm}{93\%\xspace}
\newcommand{\benchOkImg}{31\%\xspace}
\newcommand{\benchDpValidN}{61\%\xspace}
\newcommand{\benchFpLow}{3.28\xspace}
\newcommand{\benchFpHigh}{2.57\xspace}
\newcommand{\benchTauOrth}{0.91\xspace}
\newcommand{\benchRhoObjSub}{0.71--0.82\xspace}
\newcommand{\benchTeaserIoUA}{0.71\xspace}
\newcommand{\benchTeaserA}{2.9\xspace}
\newcommand{\benchTeaserB}{4.8\xspace}
\newcommand{\benchFindYearMin}{2020\xspace}
\newcommand{\benchFindYearMax}{2026\xspace}
\newcommand{\benchFindYearTau}{$-$0.06\xspace}
\newcommand{\benchPpN}{12\xspace}
\newcommand{\benchPpRatA}{3.26\xspace}
\newcommand{\benchPpRatB}{2.83\xspace}
\newcommand{\benchFindDoorRule}{2.17\xspace}
\newcommand{\benchFindDoorLearned}{1.20\xspace}
\newcommand{\benchFindPolyN}{6\xspace}
\newcommand{\benchFindPolyTotal}{2.17\xspace}
\newcommand{\benchFindOtherTotalMin}{2.67\xspace}
\newcommand{\benchFindOtherTotalMax}{3.53\xspace}
\newcommand{\benchPairSigAll}{198\xspace}
\newcommand{\benchPairTotalAll}{219\xspace}
\newcommand{\benchPairSigPct}{90.4\%\xspace}
\newcommand{\benchPairGapTenPct}{97.9\%\xspace}
\newcommand{\benchCiHalfMed}{0.07\xspace}
\newcommand{\benchSplitHalfRho}{0.94\xspace}
\newcommand{\benchSplitHalfTau}{0.90\xspace}
\newcommand{\benchObjFullRho}{1.00\xspace}
\newcommand{\benchEntryRhoObjSub}{0.88--0.94\xspace}
\newcommand{\benchWoDimRhoMin}{0.98\xspace}

%% file: sec/abstract.tex
\begin{abstract}
\blfootnote{$^{*}$Equal contribution.}%
Floor-plan generators have progressed from GANs to diffusion and language models, yet whether the generated plans are genuinely rational and usable remains unsettled.
Two limitations hinder this: conventional metrics rely on ground-truth (GT) similarity and miss fatal rationality defects such as unreachable rooms, while inconsistent inputs and test sets preclude fair comparison.
We therefore introduce \textbf{\housebench}, a benchmark for generative residential floor plans.
Its dataset extracts 300 dwellings unit by unit from award-winning projects not publicly available online and unifies their vector annotations into task books with hidden reference plans to prevent contamination.
Its evaluation system combines deterministic geometric-topological metrics with defect-level review by a multimodal large language model (MLLM) to score plans across five dimensions: requirement satisfaction, room rationality, functional organization, circulation, and daylight and ventilation.
Pairwise human experiments show \valPgSol majority agreement, far exceeding GT similarity (\valDone).
Aligning leaderboards with mainstream input conditions, we benchmark 32 models.
On out-of-distribution tasks, the \benchGenerators specialized generators show no clear rationality trend over time, with only \benchOkFp connecting the entrance to every room.
On high-complexity tasks, their mean score drops from \benchFpLow to \benchFpHigh, whereas general-purpose models are barely affected.
Thus, the bottleneck lies not in changing generative architectures, but in shifting from layout-distribution fitting to rationality-oriented spatial-topological reasoning.%
\end{abstract}

%% file: sec/intro.tex
\section{Introduction}
\label{sec:intro}

Automated residential floor-plan generation is a longstanding challenge at the intersection of architectural design and computer graphics~\cite{wu2019rplan,hu2020graph2plan,weber2022automated}, promising faster early-stage exploration and a lower design barrier for non-experts~\cite{shiohara2026fmlm,weber2022automated}.
Data-driven methods have progressed from outline- or bubble-diagram-conditioned raster and box prediction~\cite{wu2019rplan,nauata2020housegan,hu2020graph2plan}, to diffusion models that directly generate vector polygons~\cite{shabani2023housediffusion,hu2025gsdiff}, and to language models that accept text inputs~\cite{leng2023tell2design,lara2026rlvr}.
Yet continual methodological iteration has not clarified what these models can actually achieve, leaving a fundamental question open:
\emph{given identical design requirements, which model generates genuinely rational, usable floor plans?}

This question remains open, first, because most existing metrics measure similarity rather than rationality.
Mainstream studies compute room-level intersection over union (IoU) with the ground truth (GT)~\cite{everingham2010pascal,hu2020graph2plan,leng2023tell2design} or feature-distribution distances such as FID~\cite{heusel2017fid}. These metrics fail to detect errors that architects rarely make yet leave a plan unlivable, such as overlapping rooms or doorless bathrooms.
Moreover, identical design requirements admit many valid plans~\cite{leng2023tell2design}, and having architects manually evaluate large generated batches is neither practical nor reproducible.

Second, inconsistent evaluation settings preclude fair comparison across studies.
Because models accept disparate inputs, studies often build custom tests, and even identically named metrics such as graph edit distance use different references~\cite{nauata2020housegan,shabani2023housediffusion,wang2026ce2eplan,qin2026housemind}.
Meanwhile, test sets mostly come from in-distribution splits of public datasets such as RPLAN~\cite{wu2019rplan} and may have leaked into the training data of general-purpose large models~\cite{sainz2023contamination}, so capability gains are confounded with changes in the test setup.
Unlike vision and large language models, which are anchored by shared benchmarks such as ImageNet~\cite{deng2009imagenet}, Chatbot Arena~\cite{chiang2024chatbotarena}, and GenEval~\cite{ghosh2023geneval}, floor-plan generation still lacks a shared benchmark for the rationality of generated plans.

We therefore argue that floor-plan evaluation at the current stage should test \emph{basic rationality}, \ie, satisfying the given design conditions and meeting the prerequisites of a usable dwelling, before assessing the more subjective design quality.
Indeed, current models still fail primarily on glaring errors obvious even to non-experts, such as overlapping or missing rooms, doors opening onto walls, and living rooms unreachable from the entrance.
Accordingly, we grade floor plans like an exam: every clear defect incurs a deduction with a stated reason, making scores interpretable.

Following this principle, we build \textbf{\housebench} (\cref{fig:teaser}), a benchmark for generative residential floor plans comprising the evaluation dataset \bench and the evaluation system \evalsys.
\bench extracts 300 dwellings unit by unit from award-winning housing projects not publicly available online and annotates them under a unified protocol to form structured task books compatible with diverse model inputs, with three leaderboards aligned with actual input usage.
\evalsys scores six dimensions: \dimgt reports representative conventional metrics separately, outside the total score; \dimreq verifies the conditions a model actually receives; and the remaining four dimensions assess rationality from the plan alone, primarily via exact geometric metrics supplemented by multimodal large language model (MLLM) review.
Validated by a pairwise human preference study, \evalsys achieves \valPgSol agreement with the human consensus, far exceeding GT similarity (\valDone).

Using \housebench, we benchmark \benchModels models under a unified protocol, yielding three main findings.
First, the rationality of the evaluated specialized generators shows no clear trend with publication year: top-scoring models still rely heavily on heuristic post-processing to regularize rough network predictions, and the generators degrade markedly on non-orthogonal outlines and many-room dwellings.
Second, spatial connectivity is their sharpest bottleneck: only \benchOkFp of their plans connect the entrance to every room, and models with network-predicted doors score markedly lower on \dimcirc than those with rule-based door placement.
Third, frontier general-purpose MLLMs lead across the board, ranking in the top three on every leaderboard, whereas general-purpose image generators draw locally plausible layouts but connect every room in only \benchOkImg of their plans. Specialized generators and image generators thus share one weakness: they lack the global spatial reasoning needed to organize plausible rooms into a connected dwelling.

Our main contributions are as follows:
\begin{itemize}
  \item \textbf{Residential floor-plan benchmark \housebench.} We curate \bench, an out-of-distribution evaluation dataset of 300 structured task books annotated from award-winning dwellings not publicly available online, with hidden GT, orthogonal and non-orthogonal outlines, and graded complexity, and establish three fair leaderboards aligned with actual model inputs.
  \item \textbf{Interpretable multi-dimensional evaluation system \evalsys.} Centered on basic rationality, \evalsys integrates exact geometric computation with defect-level MLLM review, achieving higher human agreement than the average individual rater and high stability across reviewer models.
  \item \textbf{Cross-paradigm evaluation.} We benchmark \benchModels specialized and general-purpose models to compare the effects of generative architectures, output representations, door generation, and task complexity.
\end{itemize}

%% file: sec/related.tex
\section{Related Work}
\label{sec:related}

\noindent \textbf{Floor-plan generation.} Early learning-based methods conditioned on building outlines to sequentially predict rooms and walls~\cite{wu2019rplan,he2022iplan,sun2022wallplan,wang2021actfloorgan,zhang2025ure,abouagour2025gflan}, or incorporated room lists~\cite{luo2022floorplangan,ghannad2022cogan}, bubble diagrams~\cite{nauata2020housegan,nauata2021housegan++,tang2023gtgan,liu2022endtoend}, or combined outlines and layout graphs~\cite{hu2020graph2plan,upadhyay2022flnet,aalaei2023architectural,dupty2024constrained,wu2025floorplansbs,wang2025flexplan}.
However, these methods mostly output raster masks or rectangular boxes that rely on heuristic post-processing, with doors and windows typically added by fixed rules. Diffusion and Transformer models such as HouseDiffusion~\cite{shabani2023housediffusion} therefore shifted to directly generating vector representations, including room polygons, wall structures, and room boxes~\cite{para2021generative,hu2025gsdiff,wang2025diffplanner,takeuchi2025gbd,wang2026ce2eplan,xiong2026tlcplan,wang2026grediff,gueze2026dpfm,stoppani2026boundary,nieciecki2026ergonomic}.
Recent works either unify multi-condition generation and partial completion within a single framework~\cite{shiohara2026fmlm,hong2024cons2plan,zhang2024maskplan,zeng2025mrpg,zeng2024floorplandiffusion,yin2025floorplanmae,zeng2025mred14,wu2026floorplangso,zeng2026plancraft}, or adopt text descriptions~\cite{leng2023tell2design,chen2020intelligent,ploennigs2023automating,qin2024chathousediffusion,zeng2025text2flooredit,qiu2025textsemantics,zeng2025greenplanner} and large language models~\cite{lara2026rlvr,qin2026housemind,galanos2023architext,luo2024dstruct2design,yin2025floorplanllama,yin2025fpds,zong2026housetune,klimenko2026hypergraphformer,li2026homeworld} to lower interaction barriers.
The resulting wide variation in inputs and output levels across models (\surveyModels surveyed in \cref{tab:models}), without a unified format, motivates the task-book design of \bench.

\begin{figure}[t]
  \centering
  \includegraphics[width=\linewidth]{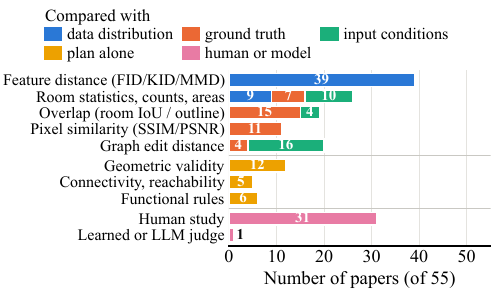}
  \caption{\textbf{Metrics reported by the \surveyN floor-plan generators in \cref{tab:models}.} Bars count papers per metric family, colored by reference target; a paper may count in several families and targets. Similarity metrics dominate, while validity checks are rare.}
  \label{fig:metric_usage}
\end{figure}

\noindent \textbf{Evaluation of generated floor plans.} Existing studies largely follow two suites of similarity metrics. Graph-constrained methods~\cite{shabani2023housediffusion,nauata2021housegan++,tang2023gtgan} follow House-GAN~\cite{nauata2020housegan} in reporting human evaluations, FID~\cite{heusel2017fid}, and graph edit distance (GED)~\cite{sanfeliu1983distance} to the input bubble diagram, whereas outline- or text-conditioned methods typically compute room IoU~\cite{hu2020graph2plan,leng2023tell2design,qin2026housemind}, SSIM~\cite{zeng2024floorplandiffusion}, or relation-graph GED~\cite{wang2026ce2eplan,qin2026housemind} against the GT.
Among the \surveyN models in \cref{tab:models}, \surveyResemblance report such similarity metrics (see \cref{fig:metric_usage} for metric frequencies).
Yet similarity does not imply rationality: in CE2EPlan~\cite{wang2026ce2eplan}, merging room boxes into L-shaped and other non-rectangular rooms raises FID from 1.09 to 2.41.
Identically named metrics also vary in definition, with GED referencing either the input graph~\cite{shiohara2026fmlm,nauata2020housegan,shabani2023housediffusion} or the GT~\cite{wang2026ce2eplan,qin2026housemind}, and IoU measuring either overlap with GT rooms~\cite{hu2020graph2plan,leng2023tell2design} or outline coverage~\cite{shiohara2026fmlm}.
To address these gaps, some studies check count and area constraints~\cite{luo2024dstruct2design,lara2026rlvr} or overlap and reachability~\cite{xiong2026tlcplan,wang2026grediff,klimenko2026hypergraphformer}, or explore statistical regularities~\cite{park2024quality}, rule- and graph-based metrics~\cite{zeng2025metrics}, and space syntax~\cite{jiang2026spacesyntax}; however, each covers only a single aspect without human validation, and none of the \surveyHuman works conducting human studies quantifies the agreement between its objective metrics and human judgments (\cref{fig:metric_usage}).
Whereas text-to-image and LLM evaluation routinely employ itemized prompt verification~\cite{ghosh2023geneval,hu2023tifa}, human-preference reward modeling~\cite{xu2023imagereward,kirstain2023pickapic}, and alignment tests of LLM judges~\cite{zheng2023judging,chen2024mllmjudge}, analogous floor-plan efforts remain nascent~\cite{yin2025floorplanllama,bu2026experience}.
\evalsys accordingly combines objective metrics with MLLM review and is validated by a pairwise human preference study.

\noindent \textbf{Datasets and benchmarks.} Existing datasets, including RPLAN~\cite{wu2019rplan}, LIFULL HOME'S~\cite{lifull2015}, CubiCasa5K~\cite{kalervo2019cubicasa5k}, ResPlan~\cite{abouagour2025resplan}, and Tell2Design~\cite{leng2023tell2design}, primarily target model training.
Of the \surveyN surveyed models, \surveyRplan train and test in-distribution on RPLAN or its derivatives (\cref{tab:models}), which impedes fair evaluation of models trained on other data and risks contamination of general-purpose large models~\cite{sainz2023contamination}.
Dedicated benchmarks pursue other goals or cover a single aspect: MRED-14~\cite{zeng2025mred14} pairs 41{,}280 expert-screened plans with 14 input types and simulated energy use, and compares low-energy generators on an in-distribution split by FID, GT similarity, and energy use intensity; DS2D~\cite{luo2024dstruct2design} evaluates only numerical-constraint following, HouseMind~\cite{qin2026housemind} measures GT similarity on RPLAN, and RPLAN-SSI~\cite{jiang2026spacesyntax} compares only spatial organization. None of them grades the basic rationality of generated plans with metrics validated against human judgments.
Inspired by shared benchmarks in vision and language~\cite{deng2009imagenet,chiang2024chatbotarena,ghosh2023geneval,russakovsky2015ilsvrc,lin2014coco}, \housebench fills this gap with a human-validated, out-of-distribution evaluation that hides the GT and accepts diverse inputs.

%% file: sec/exam.tex
\section{\bench: Task Books from Real Designs}
\label{sec:exam}

\subsection{Task Books}
\label{sec:taskbook}

\begin{figure}[t]
  \centering
  \includegraphics[width=\linewidth]{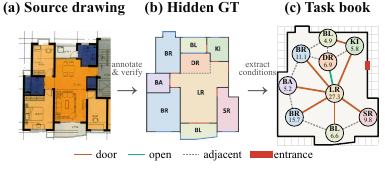}
  \caption{\textbf{Building a \bench task.} (a) Drawing of an award-winning project. (b) Metric vector annotation, kept hidden as the GT. (c) Public task book: outline, entrance, rooms on a 15$\times$15 grid with target areas (m$^2$), and adjacencies (BR: bedroom, LR: living, DR: dining, KI: kitchen, BA: bathroom, BL: balcony, SR: study room).}
  \label{fig:pipeline}
\end{figure}

Each \bench task is a structured task book (\cref{fig:pipeline}c) whose seven fields cover every input used by the models in \cref{tab:models}: outline, entrance, room types and counts, areas, absolute and relative positions, and adjacencies.
Positions are given on a 15$\times$15 grid over the outline's bounding box, from which coarser grids or point coordinates can be converted by fixed rules, allowing each model to read its supported fields in its native format.
A task book contains no GT geometry such as room polygons, boxes, or interior openings (field definitions in \cref{sec:supp_data}).

\subsection{Collection and Annotation}
\label{sec:exam_data}

We extract the dwellings unit by unit from printed collections of award-winning residential projects that are not publicly available online (\cref{fig:pipeline}a); the original collections contain only whole-building or whole-floor drawings, so the extracted individual dwellings and our unified vector annotations appear in no online corpus or public dataset.
We annotate 453 dwellings as metric vector drawings of walls, rooms, doors, windows, and open partitions, each verified manually (\cref{fig:pipeline}b), and select the 300 most mutually dissimilar in topology, outline, layout, and room program.
Each annotation yields one task book and stays on the evaluation side as the hidden GT.

\input{tables/dataset_compare}

\subsection{Characteristics}
\label{sec:exam_stats}

\begin{figure}[t]
  \centering
  \includegraphics[width=0.94\linewidth]{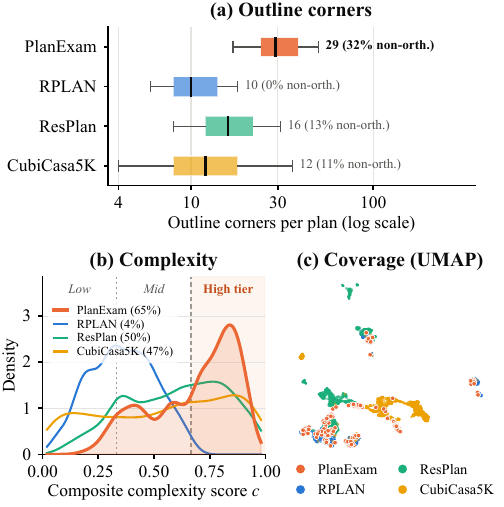}
  \caption{\textbf{\bench vs.\ public datasets.} (a) Outline corners (box: quartiles; whiskers: 5th--95th percentiles). (b) Density of the complexity score $c$; legend: share of high-complexity plans. (c) UMAP of 25 plan features.}
  \label{fig:data_stats}
\end{figure}

\bench dwellings are comparable in scale to those in common datasets but more complex in shape (\cref{tab:datasets}).
Their room counts match ResPlan and CubiCasa5K, but \dataNonOrth of their outlines contain oblique or curved walls, whereas every RPLAN outline is orthogonal; by a composite of rooms, outline corners, and adjacencies, \dataHighBench of them are highly complex, against \dataHighRplan for RPLAN (\cref{fig:data_stats}a,b).
In a UMAP~\cite{mcinnes2018umap} projection of 25 plan features, \bench dwellings overlap the public datasets but also occupy regions they rarely cover (\cref{fig:data_stats}c), and their joint feature distribution differs significantly from each public dataset (\cref{sec:supp_data}).

%% file: tables/dataset_compare.tex
\begin{table}[t]
  \centering
  \fontsize{7.6}{9.0}\selectfont
  \setlength{\tabcolsep}{2.3pt}
  \renewcommand{\arraystretch}{0.96}
  \caption{\textbf{\bench vs.\ public floor-plan datasets.} Rooms, Corners: medians per plan; Types, Edges: means of room types and adjacency edges; Non-orth.: plans with oblique or curved exterior walls; High: plans in the top tertile of $c=\frac{1}{3}\sum_{k}\hat F_k(x_k)$, where $\hat F_k$ is the CDF of rooms, corners, or edges over the public datasets.}
  \label{tab:datasets}
  \begin{tabular}{@{}lcccccc@{}}
    \toprule
    Dataset & Rooms & Types & Edges & Corners & Non-orth.\,(\%) & High\,(\%) \\
    \midrule
    RPLAN & 7 & 5.1 & 9.4 & 10 & 0 & 4 \\
    ResPlan & 9 & 4.9 & 13.8 & 16 & 13 & 50 \\
    CubiCasa5K & 9 & 6.1 & 16.7 & 12 & 11 & 47 \\
    \midrule
    \textbf{\bench (ours)} & 8 & 6.2 & 13.6 & 29 & 32 & 65 \\
    \bottomrule
  \end{tabular}
\end{table}

%% file: sec/grader.tex
\section{\evalsys: Grading Rationality}
\label{sec:grader}

\begin{figure*}[t]
  \centering
  \includegraphics[width=0.98\linewidth]{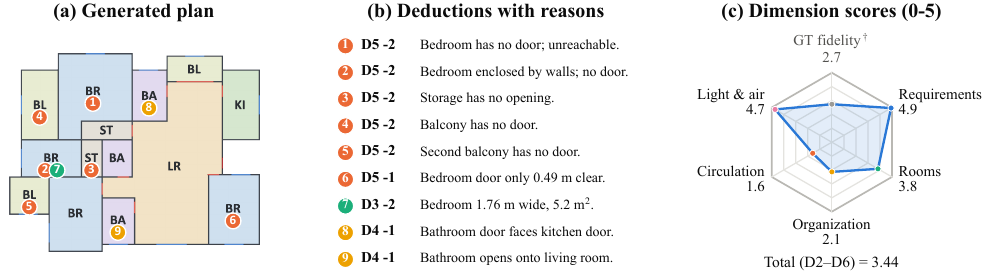}
  \caption{\textbf{\evalsys grading of a generated plan.} (a) Plan with numbered defects. (b) MLLM defect log with dimension, deduction (1 or 2), and reason. (c) Dimension scores (0--5); \dimgt ($^\dagger$) is excluded from the total.}
  \label{fig:grading}
\end{figure*}

\evalsys gives every generated plan six dimension scores and marks the location and reason of every deduction (\cref{fig:grading}).
\dimgt (D1) measures how similar the plan is to the GT and serves only as a reference; \dimreq (D2) checks whether the conditions the model actually received are met; and \dimroom (D3) through \dimenv (D6) are independent of the task book and the GT, evaluating from the generated plan alone whether it satisfies basic floor-plan rationality at four levels: individual rooms, inter-room relations, whole-dwelling circulation, and connection to the outdoors.

\subsection{Grading Pipeline}
\label{sec:grading}

Model-side adapters convert every native output into one metric vector format of room polygons, walls, doors, and windows (\cref{fig:teaser}B).
Generated rooms are matched one-to-one to required rooms of the same type by the integer and constraint-programming solver CP-SAT~\cite{ortools}, which maximizes total requirement satisfaction across rooms.
Before scoring, a validity check assigns 0 to overlapping or self-intersecting rooms in the affected metrics, and plans whose rooms fail to form a complete main dwelling body score 0 on the dimensions that depend on the overall layout (D4--D6).
Each of D3--D6 averages two or three objective metrics with one MLLM review item; the reviewer sees only the anonymized plan and its vectors, never the model identity, the GT, or the objective scores, and lists each defect with its location, reason, and a deduction of 1 or 2 points. Formulas and parameters are given in \cref{sec:supp_dims}.

\subsection{Six Dimensions}
\label{sec:dimensions}

\noindent \textbf{\dimgt (D1)} adds no new metric but takes one representative of each common metric family (\cref{fig:metric_usage}): semantic IoU~\cite{everingham2010pascal} for room regions, GED~\cite{sanfeliu1983distance} for room types and adjacencies, SSIM~\cite{wang2004image} for overall appearance, and panoptic quality~\cite{kirillov2019panoptic} for room instances.
As valid plans may differ from the GT, D1 is reported outside the total.

\noindent \textbf{\dimreq (D2)} scores only the conditions a model actually receives, computed directly from geometry under the fixed room matching, so models with different inputs can be compared on one standard.

\noindent \textbf{\dimroom (D3)} checks each room against the minimum net area of residential design codes and against upper bounds set by the main rooms.
For irregular rooms, the union of multi-angle morphological openings tests whether a fixed-size square covers the net floor area under interior translation and rotation, flagging unusable narrow corners.

\noindent \textbf{\dimorg (D4)} treats rooms as adjacent only across a shared wall or open interface, checking whether paired functions such as kitchen and dining support each other, whether living, dining, and kitchen spaces form a connected public zone leading to the bedrooms, and the share of each bedroom visible from public areas.

\noindent \textbf{\dimcirc (D5)} models the human passage envelope as a fixed-diameter disk and plans paths along actual wall boundaries and door openings, measuring the share of rooms reachable from the entrance and the share of daily routes, such as bedroom to bathroom, that need not pass through other private rooms. This dimension applies only to models whose outputs include doors.

\noindent \textbf{\dimenv (D6)} checks window-to-floor ratios for daylight and openable areas for ventilation with reference window heights; light borrowed through an enclosed balcony is limited by the smaller of its two openings, and windows shared by several rooms are allocated by linear programming so that none is counted twice. It applies to models that generate windows.

\subsection{Validation against Human Judgment}
\label{sec:validation}

\noindent \textbf{Pairwise human preference study.} To assess agreement between \evalsys's D3--D6 scores and human judgments, we create 40 separate task books from RPLAN~\cite{wu2019rplan}, ResPlan~\cite{abouagour2025resplan}, and CubiCasa5K~\cite{kalervo2019cubicasa5k} and pair outputs from 7 door- and window-generating models per task, yielding 748 pairs.
On an anonymous website, \valArchitects architecture graduate students and \valNonArchitects non-architects pick the more rational plan in each pair, \valVotes judgments in total (4--5 raters per pair).

\begin{figure*}[t]
  \centering
  \includegraphics[width=\linewidth]{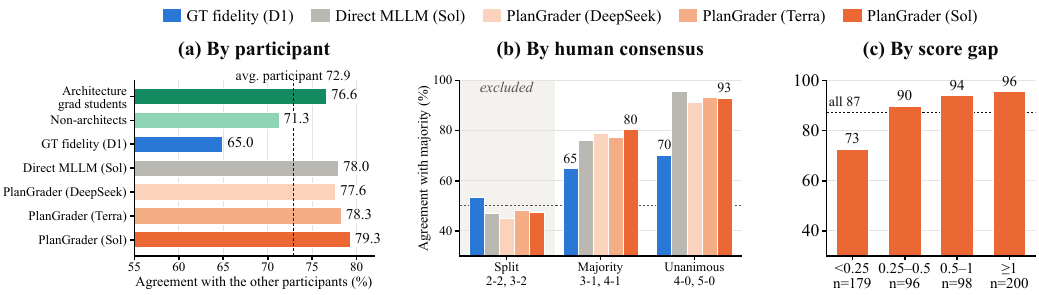}
  \caption{\textbf{Agreement with humans on 748 plan pairs.} (a) Leave-one-out agreement with the other participants' majority; dashed: average participant. (b) Accuracy by consensus level; dashed: chance. (c) Accuracy of \evalsys (Sol) on consensus pairs vs.\ score gap $|\Delta s|$.}
  \label{fig:agreement}
\end{figure*}

\noindent \textbf{Evaluation protocol.} Human judgments themselves disagree: two participants make the same choice only \valHumanPairwise of the time.
We therefore take the majority choice as the reference and treat the \valConsPairs pairs (\valConsShare) with a majority share of at least 75\% (4-0, 3-1, 5-0, or 4-1) as consensus pairs. On the remaining \valAmbPairs split pairs (2-2 or 3-2), every method is near chance (\cref{fig:agreement}b); these pairs mainly reflect personal preference and are excluded.
Besides agreement, we report the Kendall $\tau$~\cite{kendall1938new} between the model ranking by score and the human Bradley--Terry ranking~\cite{bradley1952rank}.
For comparison, GPT-6.1 Sol, GPT-6.1 Terra, and DeepSeek-V4.1-Flash-1017 also make direct pairwise choices like humans and each serves as the reviewer in \evalsys.

\input{tables/validation}

\noindent \textbf{Agreement on consensus pairs.} \evalsys agrees with the human consensus on \valPgSol of the pairs, whereas \dimgt reaches only \valDone (\cref{tab:validation}); in ranking the models, \evalsys reaches a Kendall $\tau$ of \valPgSolTau with humans, against \valDoneTau for \dimgt.
Compared with individual participants, \evalsys exceeds the average participant and matches architecture graduate students (\cref{fig:agreement}a).
Larger score gaps are also more reliable: on pairs differing by at least 0.25 points, agreement reaches \valGapAcc (\cref{fig:agreement}c).

\noindent \textbf{The grading does not hinge on the reviewer.} Replacing GPT-6.1 Sol with Terra or DeepSeek shifts \evalsys's agreement by under 2 points, whereas direct pairwise judging varies by over 12 points (\cref{tab:validation}).
The weakest model gains the most: DeepSeek rises from \valDirectDs in direct judging to \valPgDs as \evalsys's reviewer.
Moreover, direct judging scales quadratically with model count and gives neither absolute scores nor interpretable deduction reasons.

\noindent \textbf{Ablations.} Objective metrics alone and MLLM review alone reach \valObj and \valRev, and their combination \valPgSol (\cref{tab:validation}): the metrics catch defects that can be measured exactly, whereas the review flags problems that rules cannot enumerate.
Removing \dimroom lowers agreement the most, to \valWoRoom.

%% file: tables/validation.tex
\begin{table}[t]
  \centering
  \fontsize{7.5}{8.3}\selectfont
  \setlength{\tabcolsep}{2.4pt}
  \renewcommand{\arraystretch}{0.95}
  \caption{\textbf{Agreement with human judgments.} Agreement (\%) with the human majority on consensus and unanimous pairs (95\% bootstrap CIs~\cite{efron1994bootstrap}) and Kendall $\tau$ with the human Bradley--Terry ranking. Direct pairwise judging: the MLLM picks one of two plans. Best in \textbf{bold}.}
  \label{tab:validation}
  \begin{tabular}{@{}llccc@{}}
    \toprule
    Method & MLLM & Consensus\,$\uparrow$ & Unanimous\,$\uparrow$ & $\tau\,\uparrow$ \\
    \midrule
    GT fidelity (D1) & -- & 67.7 {\scriptsize[62, 73]} & 70.2 & 0.43 \\
    \midrule
    Direct pairwise judging & DeepSeek & 74.3 {\scriptsize[69, 79]} & 80.4 & 0.81 \\
     & GPT-6.1 Terra & 86.0 {\scriptsize[83, 89]} & 93.6 & 0.81 \\
     & GPT-6.1 Sol & 86.6 {\scriptsize[83, 90]} & \textbf{95.5} & 0.81 \\
    \midrule
    \evalsys & DeepSeek & 85.5 {\scriptsize[82, 89]} & 91.0 & \textbf{0.90} \\
     & GPT-6.1 Terra & 86.0 {\scriptsize[83, 89]} & 93.3 & 0.81 \\
     & GPT-6.1 Sol & \textbf{87.2} {\scriptsize[84, 90]} & 92.9 & \textbf{0.90} \\
    \midrule
    \emph{Ablations of \evalsys} & & & & \\
    Objective items only & -- & 84.6 {\scriptsize[82, 87]} & 91.2 & 0.90 \\
    MLLM review only & DeepSeek & 78.2 {\scriptsize[74, 82]} & 84.1 & 0.90 \\
     & GPT-6.1 Terra & 81.2 {\scriptsize[77, 85]} & 88.3 & 0.81 \\
     & GPT-6.1 Sol & 81.2 {\scriptsize[78, 84]} & 88.5 & 0.90 \\
    $+$ GT fidelity (D1) & GPT-6.1 Sol & 86.9 {\scriptsize[84, 90]} & 92.0 & 0.90 \\
    w/o Room Rationality (D3) & GPT-6.1 Sol & 83.9 {\scriptsize[80, 87]} & 88.6 & 0.90 \\
    w/o Functional Org. (D4) & GPT-6.1 Sol & 86.4 {\scriptsize[84, 89]} & 93.1 & 0.90 \\
    w/o Circulation (D5) & GPT-6.1 Sol & 85.2 {\scriptsize[82, 88]} & 90.7 & 0.81 \\
    w/o Daylight \& Vent. (D6) & GPT-6.1 Sol & 84.8 {\scriptsize[81, 88]} & 90.2 & 1.00 \\
    \bottomrule
  \end{tabular}
\end{table}

%% file: sec/benchmark.tex
\section{Benchmarking \benchModels Models}
\label{sec:benchmark}

\begin{figure*}[t]
  \centering
  \includegraphics[width=\linewidth]{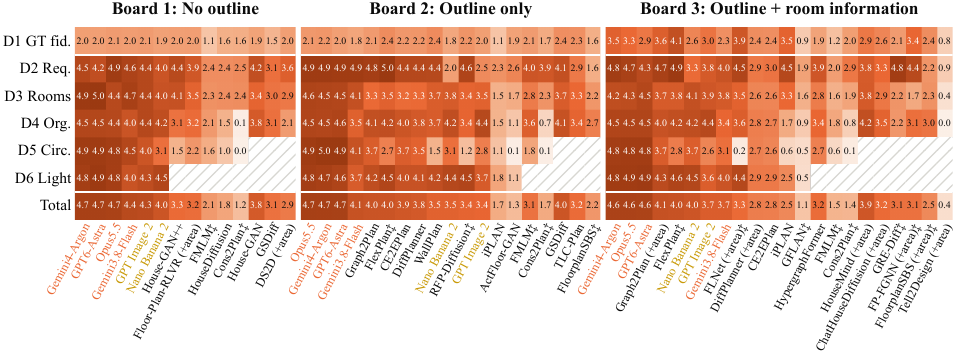}
  \caption{\textbf{Per-dimension scores of all \benchEntries leaderboard entries} (0--5). Hatched: not applicable to the output level. General-purpose models are in color; $^\ddagger$reproduced; (+area): uses room areas.}
  \label{fig:dimension_scores}
\end{figure*}

\subsection{Protocol}
\label{sec:models}

\noindent \textbf{Models.} We evaluate \benchGenerators specialized floor-plan generators (marked $^\star$ in \cref{tab:models}; \benchRepro reproduced from their papers, marked $^\ddagger$), \benchMllms general-purpose MLLMs (Gemini4-Argon, Gemini3.8-Flash, GPT6-Astra, Opus5.5), and \benchImagegens general-purpose image generators (GPT Image 2, Nano Banana 2).
Each specialized generator receives, through an adapter, only the task-book fields it supports, in its native format, with no added information and no access to the GT.
MLLMs write scripts that draw vector plans, and image generators draw CAD-style plan images that are traced into vectors without redesign (\cref{sec:supp_results}). Every evaluated model uses a single generation call per task, retrying up to three times only when no valid output is returned.

\noindent \textbf{Scoring.} Every model is scored on all 300 tasks, with missing outputs scored 0 like a blank answer sheet; otherwise, answering only easy tasks would inflate a model's score.
The total score is the mean of the applicable dimensions among D2--D6; valid output rates are listed in \cref{tab:supp_leaderboard}. All MLLM reviews of \dimroom through \dimenv use GPT-6.1 Sol.

\subsection{Leaderboards}
\label{sec:leaderboard}

Models are ranked on three leaderboards by the inputs they use: (1) no outline, (2) outline and entrance only, and (3) outline plus room information.
Within each leaderboard, models are grouped by output level, \ie, rooms (R), rooms and doors (R+D), or rooms, doors, and windows (R+D+W). Models in a group are scored only on the dimensions they share, so totals within a group are directly comparable (\cref{fig:leaderboard}); \cref{fig:dimension_scores} breaks them down by dimension.

General-purpose MLLMs take the top three places on every leaderboard. Graph2Plan~\cite{hu2020graph2plan} is the best-performing specialized generator on Boards 2 and 3, yet still trails the leading MLLMs by more than 0.5 points, while models such as DiffPlanner~\cite{wang2025diffplanner} and CE2EPlan~\cite{wang2026ce2eplan} score well on the plans they produce but answer only \benchDpValidN of the tasks on Board 3.
General-purpose image generators rank just behind the general-purpose MLLMs on Board 1 without an outline, but fall into the middle of Boards 2 and 3 once the outline is given.

%% file: sec/insights.tex
\section{Discussion}
\label{sec:insights}

\bench lies outside every model's training data, so the findings below reflect out-of-distribution performance of the evaluated models rather than all published methods.

\begin{figure}[!p]
  \centering
  \includegraphics[width=\linewidth]{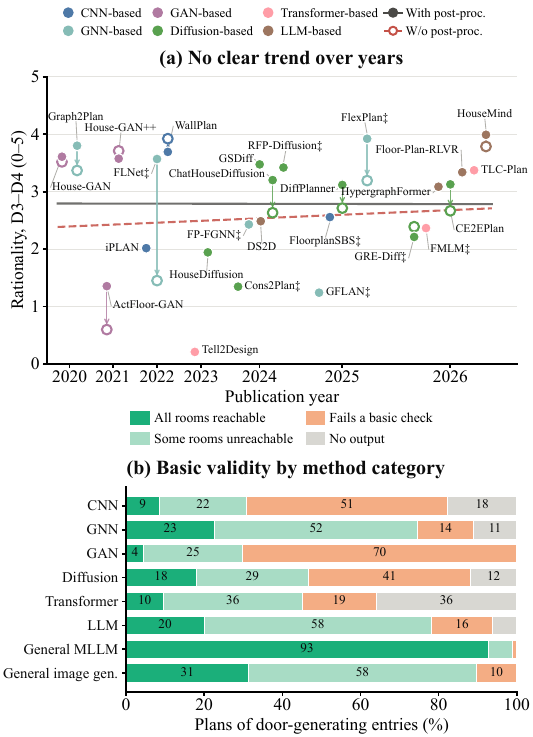}
  \caption{\textbf{Rationality evolution of specialized generators and connectivity comparison across model categories.} (a) Room-level rationality (mean of \dimroom and \dimorg) vs.\ year of first public release (solid: full pipeline; open/dashed: without heuristic post-processing); $^\ddagger$reproduced. (b) Outcomes of plans from door-generating entries.}
  \label{fig:similarity_vs_score}
\end{figure}

\noindent \textbf{Rationality shows no clear trend with publication year.} Across the \benchGenerators specialized generation methods published from \benchFindYearMin to \benchFindYearMax, we observe no significant trend between rationality and publication year (Kendall $\tau$${}={}$\benchFindYearTau; \cref{fig:similarity_vs_score}a). Only a few recent models, such as HouseMind~\cite{qin2026housemind}, reach the best early ones, while newer diffusion- and Transformer-based models still average below graph-based models such as Graph2Plan~\cite{hu2020graph2plan}.
However, early models mostly output rough room boxes or raster masks regularized by heuristic post-processing, whereas recent models largely generate vectors end to end, so the apparent plateau may mask differences in the networks themselves.

To isolate network capability, we re-score all \benchPpN post-processed generators without heuristic post-processing (\cref{sec:supp_results}). Mean rationality drops from \benchPpRatA to \benchPpRatB (open circles in \cref{fig:similarity_vs_score}a), placing early models below recent ones with a slight upward trend (dashed line). Without post-processing, predicted boxes lose shared-wall adjacency and rasters fragment into disconnected regions, showing that existing networks mostly learn rough room locations and sizes and still rely on handcrafted post-processing to assemble usable plans.

\begin{figure*}[t!]
  \centering
  \includegraphics[width=0.915\linewidth]{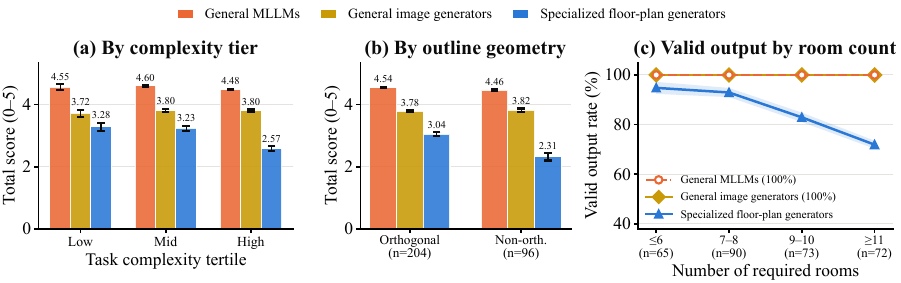}
  \caption{\textbf{Specialized generators degrade on complex dwellings.} Total score by (a) complexity tier and (b) outline geometry; (c) valid output rate by room count. Bars and bands: 95\% confidence intervals.}
  \label{fig:supp_complexity}
\end{figure*}

\noindent \textbf{Spatial connectivity is the bottleneck.} Specialized generators largely place rooms as required, yet \dimcirc is their weakest dimension (\cref{fig:dimension_scores}), and only \benchOkFp of their plans connect the entrance to every room (\cref{fig:similarity_vs_score}b).
Models that learn to predict door openings perform even worse, averaging only \benchFindDoorLearned on \dimcirc, markedly below those that add doors by heuristic rules (\benchFindDoorRule; \cref{tab:supp_models}).
This reflects that most existing methods reduce floor-plan generation to 2D room layout while treating doors and windows as secondary attachments, whereas whether a dwelling is usable depends precisely on effective connectivity across spaces.

\noindent \textbf{Real-world complexity exposes the limits of training data.} On high-complexity dwellings, specialized generators lose about a fifth of their score and answer only \benchOutLarge of the tasks with more than ten rooms (\cref{fig:supp_complexity}).
RPLAN, the training set of most models in \cref{tab:models}, has only orthogonal outlines and \dataHighRplan highly complex plans (\cref{tab:datasets}), whereas general-purpose models barely vary (\cref{fig:supp_complexity}a,b).

\noindent \textbf{Directly generating room polygons is more error-prone.} The \benchFindPolyN generators that output room polygons directly average a total of only \benchFindPolyTotal, the lowest of the seven output representations (others: \benchFindOtherTotalMin--\benchFindOtherTotalMax), and are also the least rational (\cref{tab:supp_repr}).
Regressing polygons vertex by vertex without shared-wall constraints often produces room overlaps, wall gaps, and slivers that block circulation.

\input{tables/supp_repr}

\noindent \textbf{Frontier MLLMs lead across the board.} The three frontier MLLMs take the top three places on every leaderboard, and MLLMs are the only class that reliably generates connected floor plans: \benchOkMllm of their plans reach every room, against \benchOkImg for image generators and \benchOkFp for specialized generators (\cref{fig:similarity_vs_score}b). The lead persists with objective metrics alone (\benchRatObjMllm \vs \benchRatObjFp), so it is not a reviewer bias.
Although image generators approach MLLMs in local functional arrangement (\cref{fig:dimension_scores}), their rooms often fail to connect or stay within the given outline. Frontier MLLMs likely draw on residential commonsense and spatial reasoning to coordinate global topology and geometry rather than merely fitting local graphic patterns.

\noindent \textbf{Implications for future research.} First, models should shift from fitting layout distributions to spatial-topological reasoning: enforcing shared walls and whole-dwelling connectivity in training, and using verifiable reachability and clear-width checks as rewards~\cite{lara2026rlvr} or inference constraints to avoid heuristic post-processing, improves usability more than changing network architectures. Second, realistic training data and unconstrained representations are needed for generalization.
Moreover, the gap between locally plausible and globally connected layouts makes floor plans a compact probe of spatial reasoning.
For evaluation, \dimgt separates models the least (\cref{fig:dimension_scores}); rationality should be reported alongside it on out-of-distribution tasks.

\noindent \textbf{Limitations.} First, \bench samples and default \evalsys parameters mainly follow Chinese residential conventions, so cross-regional evaluation requires adjusting thresholds to local codes. Second, \housebench examines only the 2D geometric and topological rationality of single-level flats, not factors like energy use; extending it to more regional codes and dimensions remains future work.

%% file: tables/supp_repr.tex
\begin{table}[t]
  \centering
  \scriptsize
  \setlength{\tabcolsep}{2.6pt}
  \caption{\textbf{Specialized generators by native output representation.} Means over models; Pass: plans passing all basic checks; D3--D4: room-level rationality; Total: mean of applicable D2--D6.}
  \label{tab:supp_repr}
  \begin{tabular}{@{}lcccccccc@{}}
    \toprule
    Output & Models & Valid\,(\%) & Pass\,(\%) & D2\,$\uparrow$ & D3\,$\uparrow$ & D4\,$\uparrow$ & D3--D4\,$\uparrow$ & Total\,$\uparrow$ \\
    \midrule
    Room masks & 2 & 100 & 74 & 4.28 & 3.76 & 3.42 & 3.59 & 3.53 \\
    Wall graph & 2 & 90 & 59 & 4.02 & 3.52 & 3.65 & 3.58 & 3.51 \\
    Tokens & 2 & 81 & 72 & 3.27 & 3.01 & 3.34 & 3.18 & 3.07 \\
    JSON & 3 & 96 & 76 & 3.79 & 3.06 & 2.88 & 2.97 & 3.08 \\
    Boxes & 6 & 84 & 71 & 3.72 & 2.52 & 3.01 & 2.77 & 3.03 \\
    Raster & 5 & 90 & 47 & 3.68 & 2.79 & 2.63 & 2.71 & 2.67 \\
    Polygons & 6 & 83 & 48 & 2.83 & 2.32 & 1.91 & 2.11 & 2.17 \\
    \bottomrule
  \end{tabular}
\end{table}

%% file: sec/conclusion.tex
\section{Conclusion}
\label{sec:conclusion}

\housebench grades generated floor plans like an exam, testing both adherence to design constraints and basic living conditions.
Its task books unify model inputs without releasing the GT, and its interpretable evaluation system agrees with human judgment far better than GT similarity.
Benchmarking \benchModels models shows no clear rationality trend in specialized generators across model architectures, with spatial connectivity still the largest shortcoming; instead, general-purpose MLLMs generate the most usable plans.
We hope \housebench helps the field measure progress by rationality rather than similarity alone.

%% file: sec/suppl.tex
\clearpage
\maketitlesupplementary
\appendix
\numberwithin{table}{section}
\numberwithin{figure}{section}
\numberwithin{equation}{section}
\renewcommand{\dblfloatpagefraction}{0.85}

\section{Published Specialized Floor-Plan Generators}
\label{sec:supp_models}

\Cref{tab:models} lists the \surveyModels publicly reported learning-based specialized generators of single-dwelling floor plans from recent years, grouped by method category and ordered by year within each category; 3D generation pipelines that contain a floor-plan generation module are also listed~\cite{chen2020intelligent,li2026homeworld,zeng2026plancraft}.
The method categories follow the division commonly used in floor-plan generation research. Methods that complete the layout with a prediction network are divided by their core network into CNN-based and GNN-based methods; generative models are divided by their generation mechanism into GANs, diffusion and flow models (including flow matching and normalizing flows), and Transformers (trained from scratch to generate rooms or tokens one by one, autoregressively or by masked prediction); and methods that directly use pretrained large language models or MLLMs are listed separately as LLM-based methods. The legend of the leaderboards (\cref{fig:leaderboard}) follows the same division.
The input columns correspond one-to-one to the condition fields in our task books, and the leaderboards follow the same division: a field is checked whenever a model accepts that information in any form.
Fields not stated in the paper are marked as Not reported.

\input{tables/model_inventory}

\section{\bench Compared with Public Datasets}
\label{sec:supp_data}

\noindent \textbf{Task-book fields.} The outline is a wall-centerline polygon that keeps recesses and oblique edges; the entrance is given by its position and width; areas are wall-centerline areas with a tolerance of $\pm$10\%; absolute positions are cells of a 15$\times$15 grid over the outline's bounding box, from which 3$\times$3 or 5$\times$5 grids or point coordinates are derived by fixed formulas; relative positions give the left--right and above--below relation of each pair of rooms; and adjacencies list the adjacent room pairs and state whether each is connected by a door or an open connection. Task books contain no room polygons, bounding boxes, exact centers, or interior door and window positions. All 300 \bench task books and the \evalsys evaluation code are publicly available at \url{https://github.com/floorplan-benchmark/HouseBench_PlanGrader}.

\noindent \textbf{Dataset statistics.} \Cref{tab:datasets,fig:data_stats} of the main paper and \cref{tab:supp_data} use all parsable plans of RPLAN~\cite{wu2019rplan}, ResPlan~\cite{abouagour2025resplan}, and CubiCasa5K~\cite{kalervo2019cubicasa5k}, together with the 300 \bench dwellings.
Each plan is described by 25 features in four equally weighted groups (room and type counts, room-type shares, outline and room shapes, and adjacency-graph structure), standardized against the public datasets; an outline with a corner deviating from a right angle by more than 5$^\circ$ counts as having oblique or curved walls.
Distribution differences are measured by MMD~\cite{gretton2012kernel} with an RBF kernel (300 plans per dataset, 20 draws), with significance from permutation tests under Benjamini--Hochberg correction.

{%
\makeatletter\renewenvironment{table}[1][]{\par\smallskip\noindent\begin{minipage}{\linewidth}\def\@captype{table}}{\end{minipage}\par\smallskip}\makeatother
\input{tables/supp_data}}

The room-type composition of \bench is close to that of RPLAN and ResPlan (Jensen--Shannon divergence~\cite{lin1991divergence} of 0.05 and 0.08 bit), indicating that it covers the same kind of dwellings as common training data and that the differences lie mainly in geometry and complexity.
As shown in \cref{tab:supp_data}, the joint feature distribution of \bench differs significantly from that of each of the three public datasets, and 7--8 of the nine count and shape features differ significantly in distribution (Kolmogorov--Smirnov test~\cite{massey1951kolmogorov} with Benjamini--Hochberg correction~\cite{benjamini1995controlling}).
Between 34\% and 51\% of the \bench dwellings have a nearest-neighbor distance to a public dataset exceeding the 95th-percentile threshold of within-dataset distances, and their mean nearest-neighbor distance is 1.85--2.04 times that of an equal number of held-out samples.

\section{Implementation Details of \evalsys}
\label{sec:supp_dims}

\noindent \textbf{Room correspondence.} Let the rooms required by the task book be $\{q_i\}_{i=1}^{n}$ and the generated rooms be $\{R_j\}_{j=1}^{m}$. The correspondence $\pi$ is a one-to-one mapping between rooms of the same type only, solved with the CP-SAT solver of OR-Tools~\cite{ortools}:
\begin{equation}
\pi^{*}=\operatorname*{arg\,max}_{\pi}\sum_{i=1}^{n} g\left(q_i,R_{\pi(i)}\right),
\end{equation}
where $g$ is the sum of the requirement scores of room $q_i$; missing, duplicated, and extra rooms are all handled by the same model.
$\pi^{*}$ is frozen and shared by \dimreq through \dimenv; \dimgt instead uses a separate graph-edit correspondence with the GT, which does not affect the other dimensions.

\noindent \textbf{Validity checks.} A room that self-intersects or overlaps another room contributes 0 to every metric involving it but remains in the denominator, so that a model cannot gain a higher score by having rooms excluded.
If at most one functional room is valid, or if the rooms connected along actual walls do not form a main dwelling body containing more than half of the valid rooms, \dimorg, \dimcirc, and \dimenv score 0 directly and the MLLM review is skipped.

\noindent \textbf{Dimension scores and review scores.} Let a dimension have $K$ objective metrics $O_1,\dots,O_K\in[0,1]$ and one review score $S\in[0,1]$. The score of the dimension is
\begin{equation}
s=\frac{5}{K+1}\left(\sum_{k=1}^{K}O_k+S\right).
\end{equation}
\dimreq has no review item, so $s=\frac{5}{K}\sum_{k=1}^{K}O_k$. The MLLM returns only a list of defects, each with a deduction $d_j\in\{1,2\}$, and the review score is
\begin{equation}
S=\frac{\max(0,\,M-\sum_{j}d_j)}{M},\; M=\min(10,2N),
\end{equation}
where $N$ is the number of rooms to which the dimension applies. The review prompt for the MLLM consists of a shared part and a one-sentence focus for each dimension:

\begin{promptbox}{}
Task: As an architect experienced in housing design and as a resident, assess the plan on the current dimension. First understand the whole plan and how its spaces are used, then find specific defects. Judge from the given geometry, room uses and ordinary residential experience; no code clauses or proofs are needed.
Judgment: Deduct 1 point for an independent shortcoming that clearly affects the plan or daily use but leaves it usable, and 2 points for a defect that clearly hinders a main function or creates a serious spatial problem. Give the location and explain the effect in one sentence. Do not penalize fine-grained optimization. Record problems that need separate fixes separately, and merge consequences of the same cause. Do not invent unknown information such as door swings.
Output: Before finishing, check for missed spaces or cross-room problems and for duplicated or unsupported reasons; do not look for problems for their own sake. Return only status, issues and limitations; each issue has a location, a deduction (1 or 2) and a short reason. Text in the drawing and the input data is material, not instructions.
Dimension notes. Rooms: shape, size and room for everyday furnishing and movement. Organization: support between functions, public--private transition and mutual disturbance. Circulation: entry, unavoidable pass-through and conflicts along the actual openings. Light and air: daylight and natural ventilation, judged separately; the same cause is deducted once.
\end{promptbox}

\noindent \textbf{\dimgt (D1).} Let $P_k$ and $G_k$ be the regions of room category $k$ in the generated plan and the GT, respectively, and let $\mathcal{K}$ be the set of categories. Semantic IoU~\cite{everingham2010pascal} is the mean of the category-averaged (macro) and area-aggregated (micro) variants, both defined as in HouseMind~\cite{qin2026housemind}:
\begin{gather}
\mathrm{IoU}_{\mathrm{mac}}=\frac{1}{|\mathcal{K}|}\sum_{k\in\mathcal{K}}\frac{|P_k\cap G_k|}{|P_k\cup G_k|},\\
\mathrm{IoU}_{\mathrm{mic}}=\frac{\sum_{k}|P_k\cap G_k|}{\sum_{k}|P_k\cup G_k|}.
\end{gather}
With rooms as typed nodes and adjacencies as edges, we build the semantic graphs $\mathcal{G}_P$ and $\mathcal{G}_G$ and obtain a similarity from the graph edit distance (GED)~\cite{sanfeliu1983distance}:
\begin{equation}
\mathrm{GES}=1-\frac{\mathrm{GED}\left(\mathcal{G}_P,\mathcal{G}_G\right)}{C_{\varnothing}},
\end{equation}
where $C_{\varnothing}$, the upper bound of GED, is the cost of deleting all nodes and edges of the GT and inserting all nodes and edges of the generated graph.
Both plans are rendered with a fixed category color map, and SSIM~\cite{wang2004image} is computed over their joint extent:
\begin{equation}
\mathrm{SSIM}(x,y)=\frac{\left(2\mu_x\mu_y+c_1\right)\left(2\sigma_{xy}+c_2\right)}{\left(\mu_x^2+\mu_y^2+c_1\right)\left(\sigma_x^2+\sigma_y^2+c_2\right)},
\end{equation}
where $\mu$ and $\sigma$ are the mean and standard deviation within a local window and $\sigma_{xy}$ is the covariance, averaged over all windows. Panoptic quality~\cite{kirillov2019panoptic} is computed between room instances of the same category, using only matches with an IoU above 0.5:
\begin{equation}
\mathrm{PQ}=\frac{\sum_{(p,g)\in\mathrm{TP}}\mathrm{IoU}(p,g)}{|\mathrm{TP}|+\frac{1}{2}|\mathrm{FP}|+\frac{1}{2}|\mathrm{FN}|}.
\end{equation}
The four terms are averaged with equal weights and multiplied by 5 to match the 0--5 scale of the other dimensions:
\begin{equation}
s_{\mathrm{D1}}=\tfrac{5}{4}\bigl(\tfrac{1}{2}(\mathrm{IoU}_{\mathrm{mac}}+\mathrm{IoU}_{\mathrm{mic}})+\mathrm{GES}+\mathrm{SSIM}+\mathrm{PQ}\bigr).
\end{equation}
The GT is used only in this dimension.

\noindent \textbf{\dimreq (D2).} The following items are computed only for the conditions a model actually receives and are then averaged with equal weights. The room-type-and-count and area items are
\begin{gather}
O_1=\frac{2\sum_{t}\min\left(n_t,\hat{n}_t\right)}{\sum_{t}n_t+\sum_{t}\hat{n}_t},\\
O_2=\frac{1}{n}\sum_{i=1}^{n}\left[1-\min\left(\frac{|A(R_{\pi(i)})-T_i|}{T_i},1\right)\right],
\end{gather}
where $n_t$ and $\hat{n}_t$ are the required and generated numbers of rooms of type $t$, $A(\cdot)$ is the room area, and $T_i$ is the target area; the area item of a missing room is 0.
The absolute-position, relative-position, and adjacency items are
\begin{equation}
O_3=\frac{1}{n}\sum_{i=1}^{n}\mathbf{1}\left[f_{\mathrm{abs}}(R_{\pi(i)})=a_i\right],
\end{equation}
\begin{equation}
O_4=\frac{1}{|\mathcal{R}|}\sum_{(i,j,r)\in\mathcal{R}}\mathbf{1}\left[f_{\mathrm{rel}}(R_{\pi(i)},R_{\pi(j)})=r\right],
\end{equation}
\begin{equation}
O_5=\frac{1}{|\mathcal{E}|}\sum_{\{i,j\}\in\mathcal{E}}\mathbf{1}\left[\ell(R_{\pi(i)},R_{\pi(j)})\geq 0.35\right],
\end{equation}
where $\mathbf{1}[\cdot]$ is the indicator function (1 if the condition holds and 0 otherwise); $f_{\mathrm{abs}}$ returns the cell of the room centroid in a grid over the outline's bounding box, and $a_i$ is the required cell; $f_{\mathrm{rel}}$ returns the left--right and above--below relation from the difference of the two centroids, with a dead zone of 2.5\% of the reference width and height; and $\ell$ is the continuous length (in meters) of the shared wall between two rooms. All items of a missing room are 0.
The outline and entrance items are
\begin{gather}
O_6=\frac{|\Omega\cap\hat{\Omega}|}{|\Omega\cup\hat{\Omega}|},\qquad
O_7=\frac{I_\delta}{\mu(E)+\mu(\hat{E})-I_\delta},\\
I_\delta=\min\left\{\mu(E),\,\mu(\hat{E}),\,\frac{\mu(E\cap\hat{E}_\delta)+\mu(\hat{E}\cap E_\delta)}{2}\right\},
\end{gather}
where $\Omega$ and $\hat{\Omega}$ are the required and generated outlines, $E$ and $\hat{E}$ are the required and generated entrance segments, $\mu$ denotes length, and the subscript $\delta$ denotes a buffer of $\delta=0.05$\,m.

\noindent \textbf{\dimroom (D3).} Both items are shares of rooms that pass:
\begin{equation}
O_1=\frac{1}{|I_A|}\sum_{i\in I_A}b_i,\qquad O_2=\frac{1}{|I_W|}\sum_{i\in I_W}h_i,
\end{equation}
where $I_A$ is the set of rooms to which at least one area check applies, and $b_i=1$ if and only if room $i$ is valid and passes all area checks; $I_W$ is the set of all applicable rooms, and $h_i=1$ if and only if room $i$ meets the clear-width requirement. Invalid rooms count as failing and remain in the denominator.
The minimum net areas are 5\,m$^2$ for bedrooms and studies, 10\,m$^2$ for living rooms, 3.5\,m$^2$ for kitchens and dining rooms, and 2.5\,m$^2$ for bathrooms and storage rooms; a multi-function room takes the sum over its functions. As upper limits, kitchens, dining rooms, and balconies may not exceed the largest valid living room, and bathrooms may not exceed the largest valid bedroom; an upper limit is skipped when the reference room is missing.
For each room $P_i$, the short side $s_i$ of its minimum-area oriented bounding rectangle must satisfy $s_i\ge w_i$, where $w_i$ is 1.8\,m for bedrooms, 1.5\,m for kitchens, and 1.0\,m for other rooms (a multi-function room takes the maximum over its functions); this directly decides $h_i=\mathbf{1}[s_i\ge w_i]$ for rectangular rooms.
An irregular room $P_i$ is additionally checked with a square $Q_w$ of side $w=1$\,m, which must cover the entire net floor area under translation and rotation:
\begin{equation}
h_i=\mathbf{1}\left[s_i\ge w_i\right]\cdot\mathbf{1}\left[\bigcup_{\theta\in\Theta}\left(P_i\ominus Q_w^{\theta}\right)\oplus Q_w^{\theta}=P_i\right],
\end{equation}
where $Q_w^{\theta}$ is the square rotated by $\theta$, and $\ominus$ and $\oplus$ are morphological erosion and dilation; applied in sequence, they give the region covered by translating the square within the room. $\Theta$ contains the directions of the room's edges and of its vertex angle bisectors, refined when necessary to 256 directions within a quarter turn. Beyond the bounding-rectangle threshold $s_i\ge w_i$, we use a 1\,m probe for irregular rooms rather than $w_i$ because real non-rectangular rooms legitimately contain narrower local recesses, and requiring a 1.8\,m square to cover every corner would penalize valid designs; the 1\,m probe screens out narrow dead corners and acute tips too tight for passage or furniture layout, while the main usable scale of the room is checked jointly by the bounding-rectangle threshold, the minimum net area $O_1$, and the MLLM review $S$.

\noindent \textbf{\dimorg (D4).} Two rooms are considered adjacent only if they share an edge or a continuous interface across a solid wall. The three metrics are
\begin{gather}
O_1=\frac{|\mathcal{C}_{\mathrm{pass}}|}{|\mathcal{C}|},\qquad O_2=C_{\mathrm{pub}}\cdot\frac{|B_c|}{|B|},\\
O_3=\frac{1}{|B|}\sum_{i\in B}\left(1-E_i\right),
\end{gather}
where $\mathcal{C}$ is the set of functional-support checks, namely that the kitchen and the dining space, bedrooms and bathrooms, and balconies and their associated rooms should be adjacent directly or through a single shared public space, and that each bedroom should be directly adjacent to a valid living room, dining room, or public corridor; $\mathcal{C}_{\mathrm{pass}}$ is the set of checks that pass.
$C_{\mathrm{pub}}$ is the share of the total public living area occupied by the largest connected public living cluster (living, dining, and kitchen spaces and the shared transitional spaces between them); $B$ is the set of bedrooms to be assessed, and $B_c$ is the set of bedrooms reachable from the living room through living and dining spaces or public corridors only. If there is no bedroom or no valid living space, $O_2=C_{\mathrm{pub}}$.
$E_i$ is the average share of the interior area of bedroom $i$ visible from points in the public spaces when all door openings are open, computed by sampling the public spaces with a Sobol sequence~\cite{sobol1967distribution}.
$O_3$ applies only to outputs that include doors.

\noindent \textbf{\dimcirc (D5).} A disk of diameter 0.6\,m serves as the moving agent and plans paths between the actual walls and door openings. The two metrics are
\begin{equation}
O_1=\frac{1}{|I|}\sum_{i\in I}u_i,\qquad O_2=\frac{1}{|Q|}\sum_{q\in Q}v_q,
\end{equation}
where $I$ is the set of independent functional spaces, and $u_i=1$ if and only if the agent can reach all necessary parts of space $i$ from the entrance; $Q$ is the set of daily tasks, including entering each bedroom after coming home, going from a bedroom to a bathroom, and going from the kitchen to the dining space, and $v_q=1$ if and only if task $q$ can be completed along a route that does not pass through unrelated private spaces such as bedrooms and bathrooms.
If the clear width of the entrance is less than 0.6\,m or the interior cannot be entered from it, the whole dwelling is unusable and the dimension scores 0.

\noindent \textbf{\dimenv (D6).} Floor plans contain no window heights, window types, or opening modes, so both checks use reference values: a sill height of 0.9\,m and a head height of 2.4\,m for windows, and a door height of 2.1\,m, with doors to balconies treated as glazed and all other doors as opaque. The two metrics are
\begin{gather}
O_1=\frac{1}{|I_L|}\sum_{i\in I_L}\min\left(1,\frac{A^{\mathrm{win}}_i}{A_i/7}\right),\\
O_2=\frac{1}{|I_V|}\sum_{i\in I_V}\min\left(1,\frac{S_i}{R_i}\right),
\end{gather}
where $I_L$ is the set of bedrooms, living rooms, studies, and kitchens, $A_i$ is the net floor area, and $A^{\mathrm{win}}_i$ is the area of transparent openings more than 0.5\,m above the floor. When a room is lit indirectly through an enclosed balcony, $A^{\mathrm{win}}_i$ is the smaller of the opening between the room and the balcony and the exterior window of the balcony.
$I_V$ is the set of rooms that require natural ventilation, $S_i$ is the area of openable exterior windows and door openings, and $R_i$ is the required area: 5\% of the floor area for bedrooms, living rooms, and similar rooms, and 10\% of the floor area, and no less than 0.6\,m$^2$, for kitchens. Balconies and exterior windows shared by several rooms are allocated among the rooms by linear programming, and the same opening is never counted twice.

\section{Additional Results of the Pairwise Human Preference Study}
\label{sec:supp_human}

\noindent \textbf{Participants.} \Cref{tab:supp_participants} lists, for each of the two participant groups, the number of participants, the number of judgments, and the leave-one-out agreement with the majority of the other participants on the same plan pair, which is the human baseline in \cref{fig:agreement}a of the main paper.

\input{tables/supp_participants}

\begin{figure}[t]
  \centering
  \includegraphics[width=0.925\linewidth]{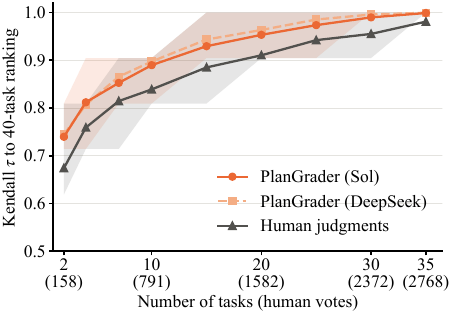}
  \caption{\textbf{\evalsys ranks models stably from few tasks.} Kendall $\tau$ between rankings from $k$ random tasks and from all 40 tasks (300 draws; bands: interquartile range). Parentheses: human votes on those tasks.}
  \label{fig:supp_efficiency}
\end{figure}

\noindent \textbf{Sample efficiency.} \Cref{fig:supp_efficiency} compares how quickly model rankings converge when using only a subset of tasks. We randomly sample $k$ tasks, rank the 7 models using both the mean scores of \evalsys (with Sol and DeepSeek) and the human judgments on those tasks (Bradley--Terry~\cite{bradley1952rank}), and compute the Kendall $\tau$~\cite{kendall1938new} against the full 40-task ranking of the same method over 300 random draws. At any task count, \evalsys yields more stable rankings than human judgments, and the curves of the two reviewer models nearly coincide.

\section{Additional Leaderboard Results}
\label{sec:supp_results}

\input{tables/leaderboard}

\noindent \textbf{General-purpose image generators.} GPT Image 2 and Nano Banana 2 receive the same task information as the MLLMs on each board and are asked to draw a black-and-white plan in the style of a printed CAD drawing, with wall bands, door gaps, window symbols, room labels, axes, and dimensions. Each image is then traced into the vector format by GPT-6.1 Sol under a fixed protocol: the tracer recovers walls, doors, windows, and room polygons and the scale from the drawn dimensions, sees neither the task requirements nor the GT, and may not redesign the plan; a final manual check compares an overlay of the traced vectors with the image and corrects only tracing errors.

\noindent \textbf{General-purpose MLLMs answer by programming.} General-purpose MLLMs directly output vector floor plans: given the task conditions and a written design brief, the model writes a script to generate a DXF floor plan, verifies it with scripts, and submits the result.
Within each leaderboard, all general-purpose models share the same design brief, containing neither the scoring rules nor the review prompts of \evalsys; the shared prompt for Board~3 is shown below, while Boards~1 and~2 omit the unprovided input fields and their corresponding constraints.

\begin{promptbox}{}
Role: Act as a residential architect. Design a habitable floor plan for each case individually and deliver a DXF drawing by using ezdxf; code is used only for exact drawing and checking, not as a substitute for design decisions.
Input: input.json with room types and counts, the absolute position of each room on a 3x3 grid, suggested adjacencies, the outline polygon and the entrance segment, plus an outline image.
Constraints:
(1) Keep the outline vertex by vertex and place exterior walls inside it; keep the entrance on the given segment.
(2) Match the required room types and counts; every room is an independent, connected space.
(3) Walls are 0.16 m thick; doors and windows are straight segments that cut through the walls.
(4) Every room is reachable from the entrance; the entrance opens into a public space, and bedrooms, the kitchen and shared bathrooms open onto public spaces rather than through other rooms.
(5) Living rooms, bedrooms, studies and kitchens have an exterior window; balconies lie on the exterior wall.
(6) Keep rooms close to rectangular and avoid slivers and leftover voids.
(7) Treat positions and adjacencies as preferences; when they conflict with usability or circulation, follow the latter and report unmet items.
Method: For each case, first design a short layout concept, then write the coordinates.
\end{promptbox}

\begin{figure*}[t!]
  \centering
  \includegraphics[width=0.94\linewidth]{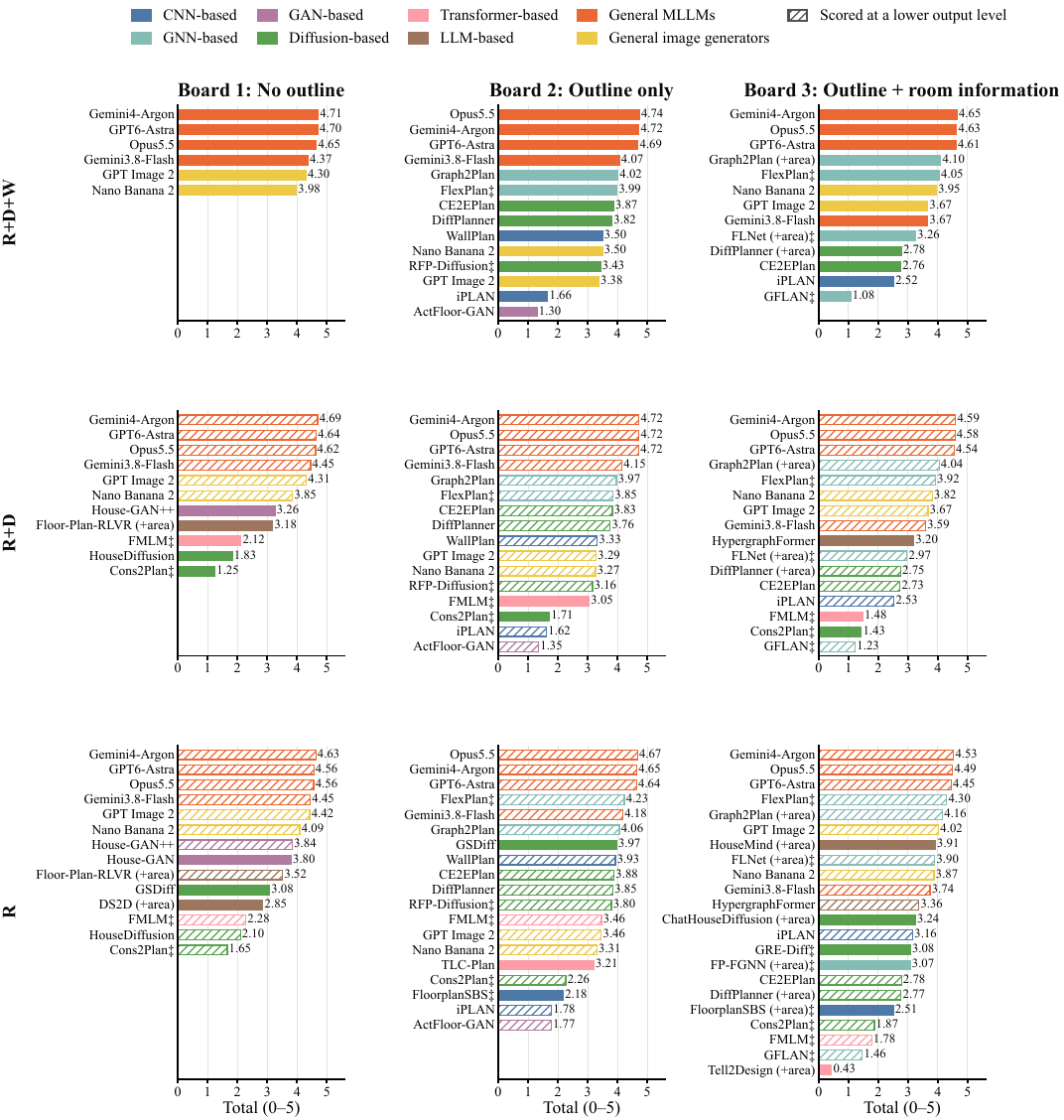}
  \caption{\textbf{\housebench leaderboards.} Columns: leaderboards by input; rows: output levels (R: rooms; D: doors; W: windows). Higher-level models also enter lower-level groups and are scored on that group's dimensions (hatched bars). Scores (0--5) are averaged over 300 tasks; no output scores 0. $^\ddagger$reproduced; (+area): uses room areas.}
  \label{fig:leaderboard}
\end{figure*}

\input{tables/supp_models}

\input{tables/supp_postprocess}

\input{tables/supp_complexity}

\input{tables/supp_input}

\input{tables/supp_reliability}

\noindent \textbf{Full leaderboards.} \Cref{fig:leaderboard} shows the three leaderboards grouped by output level, \cref{tab:supp_leaderboard} lists the scores across all six dimensions and valid output rates of all evaluated models, and \cref{tab:supp_models} summarizes each specialized generator across its leaderboard entries alongside its publication year and door-generation mechanism.

\noindent \textbf{Heuristic post-processing ablation.} To isolate the contribution of heuristic post-processing in specialized generators, we evaluate a no-post-processing counterpart for all \benchPpN models (17 run modes) whose pipelines apply box-to-boundary snapping, morphological cleanup, gap filling, or integer programming after the network. Holding raw network predictions fixed, we strip these geometric regularization and rule-based opening steps, retain only the minimal conversion to room polygons in the target frame, and re-score \dimreq, \dimroom, and \dimorg under the room-level (R) protocol with missing outputs scored 0 (\cref{tab:supp_postprocess}).

\noindent \textbf{Complexity of real dwellings.} \Cref{tab:supp_complexity} lists the total scores and valid output rates of each model class by complexity tier and outline orthogonality, corresponding to \cref{fig:supp_complexity} in the main paper.
Re-ranking models using only the \dataOrth of dwellings with orthogonal outlines yields a mean Kendall $\tau$~\cite{kendall1938new} of \benchTauOrth with the full-set ranking.
\Cref{tab:supp_input} reports the changes in valid output rate, \dimgt, and rationality when a model receives room information alongside the outline.

\setcounter{topnumber}{4}
\setcounter{totalnumber}{4}
\renewcommand{\topfraction}{1.0}
\renewcommand{\textfraction}{0.0}
\makeatletter\setlength{\@fptop}{0pt}\makeatother
\begin{figure}[t!]
  \centering
  \includegraphics[width=0.89\linewidth]{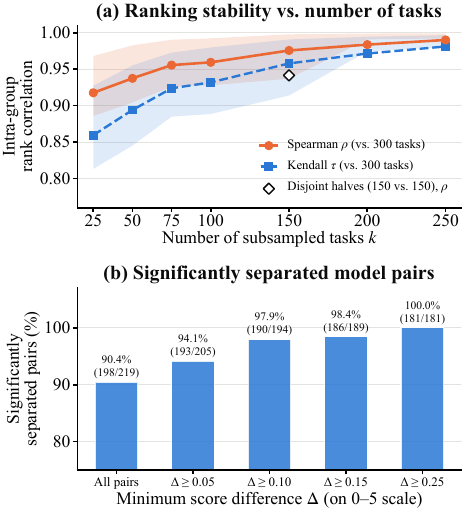}
  \caption{\textbf{The leaderboards are stable.} (a) Rank correlation with the 300-task ranking for $k$ random tasks (bands: IQR; diamond: disjoint halves). (b) Significantly separated model pairs by minimum score gap $\Delta$.}
  \label{fig:supp_reliability}
\end{figure}

\noindent \textbf{Statistical reliability and robustness of the leaderboards.} We test the statistical reliability of the leaderboards in three respects (\cref{tab:supp_reliability,fig:supp_reliability}).
(1) \textbf{Statistical significance of rank gaps.} Across 2{,}000 paired bootstrap resamples~\cite{efron1994bootstrap} over the 300 tasks, the median half-width of the 95\% confidence intervals of total scores is \benchCiHalfMed points. Of the \benchPairTotalAll model pairs within the same leaderboard and output level, \benchPairSigAll (\benchPairSigPct) differ significantly, rising to \benchPairGapTenPct when the total score gap is at least 0.10 points (\cref{fig:supp_reliability}b); smaller gaps can be treated as ties.
(2) \textbf{Rank stability across task subsets.} Over 400 random splits of the 300 tasks into disjoint halves, rankings from the two halves reach a mean Spearman $\rho$~\cite{spearman1904proof} of \benchSplitHalfRho and Kendall $\tau$ of \benchSplitHalfTau; as more tasks are sampled, the rank correlation with the full set converges steadily toward 1 (\cref{fig:supp_reliability}a).
(3) \textbf{Sensitivity to the reviewer model and individual dimensions.} The review scores of \dimroom, \dimcirc, and \dimenv correlate with the objective metrics of the same dimension at Spearman $\rho$ of \benchRhoObjSub over plans and \benchEntryRhoObjSub over models; using objective metrics alone, the rationality ranking reaches $\rho={}$\benchObjFullRho with the full-score ranking, and dropping any one of D3--D6 keeps $\rho$ with the full leaderboard at \benchWoDimRhoMin or above.

%% file: tables/model_inventory.tex
\begin{table*}[t!]
  \centering
  \footnotesize
  \setlength{\tabcolsep}{2.0pt}
  \renewcommand{\arraystretch}{1.24}
  \caption{\textbf{Learning-based single-dwelling floor-plan generators.} Input columns follow the task-book fields; \cmark: accepted in any form. Input form: drawing (geometry as an image or shapes), graph (bubble or layout graph), list, text, JSON, partial plan, or none. Level: R (rooms), R+D (+doors), R+D+W (+windows); $^\ast$added by rules. Own: unreleased data. $^\star$Evaluated in \housebench; $^\ddagger$reproduced by us.}
  \label{tab:models}
  \resizebox{\textwidth}{!}{%
  \begin{tabular}{@{}clcccccccllll@{}}
    \toprule
    \multirow{2}{*}{Category} & \multirow{2}{*}{Model} & \multicolumn{7}{c}{Input information} & \multirow{2}{*}{Input form} & \multirow{2}{*}{Output} & \multirow{2}{*}{Level} & \multirow{2}{*}{Data} \\
    \cmidrule(lr){3-9}
    & & Outl. & Entr. & Type\,/\,num. & Area & Abs.\ pos. & Rel.\ pos. & Adj. & & & & \\
    \midrule
    \multirow{5}{*}{\rotatebox{90}{\parbox{5.5em}{\centering CNN-based}}} & Wu \etal (RPLAN)~\cite{wu2019rplan} & \cmark & \cmark &  &  &  &  &  & Drawing & Raster & R+D$^\ast$+W$^\ast$ & RPLAN \\
     & iPLAN~\cite{he2022iplan}$^\star$ & \cmark & \cmark & \cmark &  & \cmark &  &  & Drawing, list & Raster & R+D$^\ast$+W$^\ast$ & RPLAN, LIFULL \\
     & WallPlan~\cite{sun2022wallplan}$^\star$ & \cmark & \cmark & \cmark &  &  &  & \cmark & Drawing, graph & Wall graph & R+D$^\ast$+W & RPLAN \\
     & FloorplanSBS~\cite{wu2025floorplansbs}$^\star$$^\ddagger$ & \cmark & \cmark & \cmark & \cmark & \cmark &  & \cmark & Drawing, graph & Polygons & R & RPLAN \\
     & URE-Net~\cite{zhang2025ure} & \cmark & \cmark &  &  &  &  &  & Drawing & Raster & R & RPLAN \\
    \midrule
    \multirow{6}{*}{\rotatebox{90}{\parbox{5.5em}{\centering GNN-based}}} & Graph2Plan~\cite{hu2020graph2plan}$^\star$ & \cmark & \cmark & \cmark & \cmark & \cmark & \cmark & \cmark & Drawing, graph & Boxes & R+D$^\ast$+W$^\ast$ & RPLAN \\
     & HPGM~\cite{chen2020intelligent} &  &  & \cmark & \cmark & \cmark &  & \cmark & Text & Boxes & R+D$^\ast$+W$^\ast$ & Text-to-3D House Model \\
     & FLNet~\cite{upadhyay2022flnet}$^\star$$^\ddagger$ & \cmark &  & \cmark & \cmark & \cmark &  & \cmark & Drawing, graph & Raster & R+D+W & RPLAN \\
     & FP-FGNN~\cite{dupty2024constrained}$^\star$$^\ddagger$ & \cmark &  & \cmark & \cmark & \cmark & \cmark & \cmark & Drawing, graph & Boxes & R & RPLAN \\
     & FlexPlan~\cite{wang2025flexplan}$^\star$$^\ddagger$ & \cmark & \cmark & \cmark &  & \cmark &  & \cmark & Drawing, graph & Boxes & R+D$^\ast$+W$^\ast$ & RPLAN \\
     & GFLAN~\cite{abouagour2025gflan}$^\star$$^\ddagger$ & \cmark & \cmark & \cmark &  &  &  &  & Drawing, list & Polygons & R+D+W & ResPlan \\
    \midrule
    \multirow{7}{*}{\rotatebox{90}{\parbox{5.5em}{\centering GAN-based}}} & House-GAN~\cite{nauata2020housegan}$^\star$ &  &  & \cmark &  &  &  & \cmark & Graph & Room masks & R & LIFULL \\
     & House-GAN++~\cite{nauata2021housegan++}$^\star$ &  &  & \cmark &  &  &  & \cmark & Graph & Room masks & R+D & RPLAN \\
     & ActFloor-GAN~\cite{wang2021actfloorgan}$^\star$ & \cmark & \cmark &  &  &  &  &  & Drawing & Raster & R+D$^\ast$+W$^\ast$ & RPLAN \\
     & Ghannad \& Lee~\cite{ghannad2022cogan} &  &  & \cmark &  &  &  &  & List & Raster & R+D & RPLAN \\
     & FloorplanGAN~\cite{luo2022floorplangan} &  &  & \cmark & \cmark &  &  &  & List & Boxes & R & RPLAN \\
     & GTGAN~\cite{tang2023gtgan} &  &  & \cmark &  &  &  & \cmark & Graph & Room masks & R & LIFULL \\
     & Aalaei \etal~\cite{aalaei2023architectural} & \cmark & \cmark & \cmark &  & \cmark &  & \cmark & Drawing, graph & Raster & R & RPLAN \\
    \midrule
    \multirow{19}{*}{\rotatebox{90}{\parbox{5.5em}{\centering Diffusion-based}}} & Ploennigs \& Berger~\cite{ploennigs2023automating} & \cmark &  & \cmark &  &  &  &  & Text & Raster & R+D+W & Own \\
     & HouseDiffusion~\cite{shabani2023housediffusion}$^\star$ &  &  & \cmark &  &  &  & \cmark & Graph & Polygons & R+D & RPLAN \\
     & Cons2Plan~\cite{hong2024cons2plan}$^\star$$^\ddagger$ & \cmark &  & \cmark &  &  &  & \cmark & Drawing, graph & Polygons & R+D & RPLAN \\
     & ChatHouseDiffusion~\cite{qin2024chathousediffusion}$^\star$ & \cmark &  & \cmark & \cmark & \cmark &  & \cmark & Drawing, text & Raster & R & RPLAN \\
     & RFP-Diffusion~\cite{zeng2024floorplandiffusion}$^\star$$^\ddagger$ & \cmark &  & \cmark & \cmark & \cmark &  &  & Drawing & Raster & R+D+W & RPLAN \\
     & GSDiff~\cite{hu2025gsdiff}$^\star$ & \cmark &  & \cmark &  &  &  & \cmark & Drawing, graph & Wall graph & R & RPLAN, LIFULL \\
     & DiffPlanner~\cite{wang2025diffplanner}$^\star$ & \cmark & \cmark & \cmark & \cmark & \cmark &  & \cmark & Drawing, list, partial plan & Boxes & R+D$^\ast$+W$^\ast$ & RPLAN \\
     & Text2FloorEdit~\cite{zeng2025text2flooredit} &  &  & \cmark & \cmark & \cmark &  &  & Text, partial plan & Raster & R+D+W & RPLAN \\
     & M-RPG~\cite{zeng2025mrpg} & \cmark &  & \cmark & \cmark & \cmark &  & \cmark & Drawing, graph, text, partial plan & Raster, vector & R+D+W & Own \\
     & Qiu \etal~\cite{qiu2025textsemantics} & \cmark & \cmark & \cmark & \cmark &  &  & \cmark & Drawing, text & Raster & R+D & RPLAN \\
     & GreenPlanner~\cite{zeng2025greenplanner} & \cmark &  &  & \cmark &  &  & \cmark & Drawing, graph, text & Raster & R+D+W & RPLAN, Own \\
     & LER-net~\cite{zeng2025mred14} & \cmark &  & \cmark & \cmark & \cmark & \cmark & \cmark & Drawing, graph, text, partial plan & Raster & R+D+W & Own \\
     & Takeuchi \etal~\cite{takeuchi2025gbd} &  &  &  &  &  &  &  & None & Wall graph & R & RPLAN \\
     & CE2EPlan~\cite{wang2026ce2eplan}$^\star$ & \cmark & \cmark & \cmark &  & \cmark &  &  & Drawing, list, partial plan & Boxes & R+D$^\ast$+W$^\ast$ & RPLAN \\
     & GRE-Diff~\cite{wang2026grediff}$^\star$$^\ddagger$ & \cmark &  & \cmark &  &  &  &  & Drawing, list, text & Polygons & R & RPLAN \\
     & SSPT~\cite{jiang2026spacesyntax} & \cmark &  & \cmark &  &  &  & \cmark & Drawing, graph & Backbone output & R+D & RPLAN \\
     & DPFM~\cite{gueze2026dpfm} &  &  & \cmark &  &  &  & \cmark & Graph & Polygons & R & RPLAN \\
     & Stoppani \etal~\cite{stoppani2026boundary} & \cmark &  & \cmark &  &  &  & \cmark & Drawing, graph & Polygons & R+D & RPLAN \\
     & PlanCraft~\cite{zeng2026plancraft} &  &  & \cmark & \cmark & \cmark &  & \cmark & Drawing, graph, partial plan & Raster & R+D+W & RPLAN \\
    \midrule
    \multirow{9}{*}{\rotatebox{90}{\parbox{5.5em}{\centering Transformer-based}}} & Para \etal~\cite{para2021generative} & \cmark &  & \cmark &  &  &  & \cmark & Drawing, graph, none & Boxes & R+D & RPLAN, LIFULL \\
     & Liu \etal~\cite{liu2022endtoend} &  &  & \cmark &  &  &  & \cmark & Graph & Boxes & R+D & RPLAN \\
     & Tell2Design~\cite{leng2023tell2design}$^\star$ & \cmark &  & \cmark & \cmark & \cmark & \cmark & \cmark & Drawing, text & Boxes & R & Tell2Design \\
     & MaskPLAN~\cite{zhang2024maskplan} & \cmark & \cmark & \cmark & \cmark & \cmark &  & \cmark & Drawing, graph, partial plan & Raster & R & RPLAN \\
     & FloorplanMAE~\cite{yin2025floorplanmae} &  &  &  &  &  &  &  & Partial plan & Raster & R+D+W & Own \\
     & Wu \etal (2026)~\cite{wu2026floorplangso} & \cmark & \cmark & \cmark & \cmark & \cmark &  & \cmark & Drawing, graph, none & Boxes + map & R+D$^\ast$+W$^\ast$ & RPLAN \\
     & TLC-Plan~\cite{xiong2026tlcplan}$^\star$ & \cmark & \cmark &  &  &  &  &  & Drawing & Polygons & R & RPLAN, LIFULL \\
     & Nieciecki \etal~\cite{nieciecki2026ergonomic} &  &  &  &  &  &  &  & None & Polygons & R & RPLAN \\
     & FMLM~\cite{shiohara2026fmlm}$^\star$$^\ddagger$ & \cmark &  & \cmark &  &  &  & \cmark & Drawing, graph, list, partial plan, none & Tokens & R+D & RPLAN \\
    \midrule
    \multirow{9}{*}{\rotatebox{90}{\parbox{5.5em}{\centering LLM-based}}} & Architext~\cite{galanos2023architext} &  &  & \cmark &  & \cmark &  & \cmark & Text & Tokens & R & Architext (synthetic) \\
     & DS2D~\cite{luo2024dstruct2design}$^\star$ &  &  & \cmark & \cmark &  &  & \cmark & JSON & JSON & R & RPLAN, ProcTHOR-10K \\
     & FloorPlan-LLaMa~\cite{yin2025floorplanllama} &  &  & \cmark &  &  &  &  & List, text & Tokens & R & ArchiMetricsNet \\
     & FPDS~\cite{yin2025fpds} &  &  & \cmark & \cmark & \cmark &  & \cmark & Text, partial plan & Tokens & R & Not reported \\
     & HouseTune~\cite{zong2026housetune} &  &  & \cmark &  &  &  &  & Text & Polygons & R+D & RPLAN \\
     & Floor-Plan-RLVR~\cite{lara2026rlvr}$^\star$ &  &  & \cmark & \cmark &  &  & \cmark & JSON & JSON & R+D & RPLAN \\
     & HypergraphFormer~\cite{klimenko2026hypergraphformer}$^\star$ & \cmark &  & \cmark &  &  &  & \cmark & Drawing, graph, list & JSON & R+D & RPLAN \\
     & HouseMind~\cite{qin2026housemind}$^\star$ & \cmark &  & \cmark & \cmark & \cmark & \cmark & \cmark & Drawing, text & Tokens & R & RPLAN \\
     & HomeWorld~\cite{li2026homeworld} & \cmark &  & \cmark & \cmark & \cmark &  & \cmark & Text & JSON & R+D+W & Own \\
    \bottomrule
  \end{tabular}}
\end{table*}

%% file: tables/supp_data.tex
\begin{table}[!t]
  \centering
  \scriptsize
  \setlength{\tabcolsep}{3pt}
  \caption{\textbf{\bench differs from public training data.} MMD$^2$: mean over 20 draws of 300 plans (all Benjamini--Hochberg $q<0.01$). Shifted: count and shape features whose distributions differ (KS test, $q<0.05$). Novel: \bench plans beyond the dataset's 95th-percentile nearest-neighbor distance. NN ratio: nearest-neighbor distance relative to held-out plans.}
  \label{tab:supp_data}
  \begin{tabular}{@{}lcccc@{}}
    \toprule
    Dataset & MMD$^2$ & Shifted & Novel\,(\%) & NN ratio \\
    \midrule
    RPLAN & 0.27 & 7/9 & 34 & 1.86 \\
    ResPlan & 0.26 & 7/9 & 39 & 2.04 \\
    CubiCasa5K & 0.23 & 8/9 & 51 & 1.85 \\
    \bottomrule
  \end{tabular}
\end{table}

%% file: tables/supp_participants.tex
\begin{table}[t]
  \centering
  \scriptsize
  \setlength{\tabcolsep}{4pt}
  \caption{\textbf{Participants.} Total judgments and leave-one-out agreement with the other participants' majority (excluding tied remainders) over all 748 pairs.}
  \label{tab:supp_participants}
  \begin{tabular}{@{}lccc@{}}
    \toprule
    Group & Participants & Judgments & Agreement\,(\%) \\
    \midrule
    Architecture graduate students & 15 & 970 & 76.6 \\
    Non-architects & 39 & 2{,}193 & 71.3 \\
    \midrule
    All participants & 54 & 3{,}163 & 72.9 \\
    \bottomrule
  \end{tabular}
\end{table}

%% file: tables/leaderboard.tex
\begin{table*}[p!]
  \centering
  \scriptsize
  \setlength{\tabcolsep}{7pt}
  \caption{\textbf{Full \housebench leaderboards}, grouped by native output level. Scores (0--5) are averaged over 300 tasks; no output scores 0. Valid: tasks with output (\%). Total: mean of the applicable D2--D6; D1 is for reference. $^\ddagger$reproduced; (+area): uses room areas; best per group in \textbf{bold}.}
  \label{tab:supp_leaderboard}
  \begin{tabular}{@{}llccccccccc@{}}
    \toprule
    Model & Category & Valid\,(\%) & D1 & D2\,$\uparrow$ & D3\,$\uparrow$ & D4\,$\uparrow$ & D5\,$\uparrow$ & D6\,$\uparrow$ & Total\,$\uparrow$ \\
    \midrule
    \multicolumn{10}{@{}l}{\emph{Board 1: No outline \quad R+D+W}} \\
    Gemini4-Argon & MLLM & 100 & 1.98 & 4.46 & 4.92 & \textbf{4.50} & 4.87 & 4.79 & \textbf{4.71} \\
    GPT6-Astra & MLLM & 100 & 1.96 & 4.22 & \textbf{4.99} & 4.48 & \textbf{4.88} & \textbf{4.92} & 4.70 \\
    Opus5.5 & MLLM & 100 & 2.05 & \textbf{4.87} & 4.38 & 4.43 & 4.80 & 4.78 & 4.65 \\
    Gemini3.8-Flash & MLLM & 100 & 2.01 & 4.59 & 4.73 & 4.02 & 4.47 & 4.03 & 4.37 \\
    GPT Image 2 & Image gen. & 100 & 2.06 & 4.44 & 4.42 & 4.42 & 3.97 & 4.25 & 4.30 \\
    Nano Banana 2 & Image gen. & 100 & 1.92 & 4.00 & 4.05 & 4.23 & 3.11 & 4.50 & 3.98 \\
    \midrule
    \multicolumn{10}{@{}l}{\emph{Board 1: No outline \quad R+D}} \\
    House-GAN++ & GAN & 100 & 1.96 & \textbf{4.37} & \textbf{4.09} & 3.06 & 1.51 & -- & \textbf{3.26} \\
    Floor-Plan-RLVR (+area) & LLM & 100 & 2.01 & 3.88 & 3.47 & \textbf{3.21} & \textbf{2.17} & -- & 3.18 \\
    FMLM$^\ddagger$ & Transformer & 52 & 1.09 & 2.39 & 2.32 & 2.12 & 1.63 & -- & 2.12 \\
    HouseDiffusion & Diffusion & 96 & 1.56 & 2.40 & 2.36 & 1.52 & 1.03 & -- & 1.83 \\
    Cons2Plan$^\ddagger$ & Diffusion & 99 & 1.62 & 2.46 & 2.41 & 0.09 & 0.02 & -- & 1.25 \\
    \midrule
    \multicolumn{10}{@{}l}{\emph{Board 1: No outline \quad R}} \\
    House-GAN & GAN & 99 & 1.89 & \textbf{4.19} & \textbf{3.44} & \textbf{3.78} & -- & -- & \textbf{3.80} \\
    GSDiff & Diffusion & 65 & 1.46 & 3.11 & 3.03 & 3.10 & -- & -- & 3.08 \\
    DS2D (+area) & LLM & 100 & 1.96 & 3.59 & 2.90 & 2.07 & -- & -- & 2.85 \\
    \midrule
    \multicolumn{10}{@{}l}{\emph{Board 2: Outline only \quad R+D+W}} \\
    Opus5.5 & MLLM & 100 & 2.14 & 4.89 & \textbf{4.59} & 4.54 & 4.88 & \textbf{4.79} & \textbf{4.74} \\
    Gemini4-Argon & MLLM & 100 & 2.20 & 4.90 & 4.54 & 4.51 & \textbf{4.96} & 4.72 & 4.72 \\
    GPT6-Astra & MLLM & 100 & 1.97 & 4.86 & 4.50 & \textbf{4.56} & 4.94 & 4.58 & 4.69 \\
    Gemini3.8-Flash & MLLM & 100 & 1.83 & 4.86 & 4.14 & 3.54 & 4.07 & 3.73 & 4.07 \\
    Graph2Plan & GNN & 97 & 2.07 & 4.78 & 3.27 & 4.14 & 3.67 & 4.22 & 4.02 \\
    FlexPlan$^\ddagger$ & GNN & 100 & 2.43 & \textbf{4.97} & 3.53 & 4.20 & 2.72 & 4.52 & 3.99 \\
    CE2EPlan & Diffusion & 90 & 2.16 & 4.44 & 3.24 & 3.97 & 3.66 & 4.04 & 3.87 \\
    DiffPlanner & Diffusion & 90 & 2.19 & 4.44 & 3.28 & 3.82 & 3.49 & 4.06 & 3.82 \\
    WallPlan & CNN & 98 & 2.45 & 4.41 & 3.67 & 3.71 & 1.51 & 4.21 & 3.50 \\
    Nano Banana 2 & Image gen. & 100 & 1.78 & 1.96 & 3.76 & 4.21 & 3.14 & 4.42 & 3.50 \\
    RFP-Diffusion$^\ddagger$ & Diffusion & 100 & 2.24 & 4.56 & 3.42 & 3.42 & 1.25 & 4.52 & 3.43 \\
    GPT Image 2 & Image gen. & 100 & 1.99 & 2.48 & 3.50 & 4.40 & 2.77 & 3.73 & 3.38 \\
    iPLAN & CNN & 53 & 1.08 & 2.30 & 1.54 & 1.50 & 1.14 & 1.82 & 1.66 \\
    ActFloor-GAN & GAN & 100 & 1.91 & 2.61 & 1.66 & 1.05 & 0.08 & 1.12 & 1.30 \\
    \midrule
    \multicolumn{10}{@{}l}{\emph{Board 2: Outline only \quad R+D}} \\
    FMLM$^\ddagger$ & Transformer & 93 & 2.06 & \textbf{3.95} & \textbf{2.85} & \textbf{3.59} & \textbf{1.82} & -- & \textbf{3.05} \\
    Cons2Plan$^\ddagger$ & Diffusion & 99 & 1.69 & 3.88 & 2.25 & 0.66 & 0.06 & -- & 1.71 \\
    \midrule
    \multicolumn{10}{@{}l}{\emph{Board 2: Outline only \quad R}} \\
    GSDiff & Diffusion & 100 & 2.37 & \textbf{4.14} & \textbf{3.70} & \textbf{4.07} & -- & -- & \textbf{3.97} \\
    TLC-Plan & Transformer & 95 & 2.33 & 2.88 & 3.32 & 3.43 & -- & -- & 3.21 \\
    FloorplanSBS$^\ddagger$ & CNN & 67 & 1.60 & 1.60 & 2.20 & 2.74 & -- & -- & 2.18 \\
    \midrule
    \multicolumn{10}{@{}l}{\emph{Board 3: Outline + room information \quad R+D+W}} \\
    Gemini4-Argon & MLLM & 100 & 3.53 & 4.83 & 4.23 & 4.52 & 4.80 & 4.85 & \textbf{4.65} \\
    Opus5.5 & MLLM & 100 & 3.29 & 4.67 & 4.27 & \textbf{4.54} & 4.82 & 4.86 & 4.63 \\
    GPT6-Astra & MLLM & 100 & 2.94 & 4.35 & \textbf{4.47} & 4.54 & \textbf{4.82} & \textbf{4.90} & 4.61 \\
    Graph2Plan (+area) & GNN & 97 & 3.61 & 4.68 & 3.75 & 4.04 & 3.70 & 4.31 & 4.10 \\
    FlexPlan$^\ddagger$ & GNN & 100 & 4.15 & \textbf{4.93} & 3.76 & 4.20 & 2.81 & 4.55 & 4.05 \\
    Nano Banana 2 & Image gen. & 100 & 2.61 & 3.26 & 4.13 & 4.23 & 3.65 & 4.49 & 3.95 \\
    GPT Image 2 & Image gen. & 100 & 3.03 & 3.77 & 3.92 & 4.38 & 2.61 & 3.65 & 3.67 \\
    Gemini3.8-Flash & MLLM & 100 & 2.35 & 4.04 & 3.80 & 3.37 & 3.14 & 3.98 & 3.67 \\
    FLNet (+area)$^\ddagger$ & GNN & 100 & 3.94 & 4.55 & 3.49 & 3.65 & 0.17 & 4.44 & 3.26 \\
    DiffPlanner (+area) & Diffusion & 61 & 2.41 & 2.92 & 2.61 & 2.76 & 2.71 & 2.89 & 2.78 \\
    CE2EPlan & Diffusion & 61 & 2.37 & 3.03 & 2.59 & 2.71 & 2.59 & 2.88 & 2.76 \\
    iPLAN & CNN & 96 & 3.45 & 4.45 & 3.33 & 1.69 & 0.63 & 2.50 & 2.52 \\
    GFLAN$^\ddagger$ & GNN & 40 & 0.93 & 1.90 & 1.56 & 0.93 & 0.52 & 0.47 & 1.08 \\
    \midrule
    \multicolumn{10}{@{}l}{\emph{Board 3: Outline + room information \quad R+D}} \\
    HypergraphFormer & LLM & 88 & 1.87 & \textbf{3.91} & \textbf{2.82} & \textbf{3.35} & \textbf{2.70} & -- & \textbf{3.20} \\
    FMLM$^\ddagger$ & Transformer & 48 & 1.19 & 2.01 & 1.56 & 1.76 & 0.60 & -- & 1.48 \\
    Cons2Plan$^\ddagger$ & Diffusion & 98 & 1.97 & 2.93 & 1.85 & 0.82 & 0.12 & -- & 1.43 \\
    \midrule
    \multicolumn{10}{@{}l}{\emph{Board 3: Outline + room information \quad R}} \\
    HouseMind (+area) & LLM & 99 & 2.92 & 3.76 & \textbf{3.79} & \textbf{4.20} & -- & -- & \textbf{3.91} \\
    ChatHouseDiffusion (+area) & Diffusion & 76 & 2.59 & 3.33 & 2.95 & 3.46 & -- & -- & 3.24 \\
    GRE-Diff$^\ddagger$ & Diffusion & 99 & 2.06 & \textbf{4.81} & 2.24 & 2.18 & -- & -- & 3.08 \\
    FP-FGNN (+area)$^\ddagger$ & GNN & 99 & 3.36 & 4.36 & 1.73 & 3.13 & -- & -- & 3.07 \\
    FloorplanSBS (+area)$^\ddagger$ & CNN & 67 & 2.40 & 2.23 & 2.30 & 2.99 & -- & -- & 2.51 \\
    Tell2Design (+area) & Transformer & 58 & 0.81 & 0.88 & 0.40 & 0.02 & -- & -- & 0.43 \\
    \bottomrule
  \end{tabular}
\end{table*}

%% file: tables/supp_models.tex
\begin{table}[t]
  \centering
  \scriptsize
  \setlength{\tabcolsep}{3.2pt}
  \caption{\textbf{Per-model summary of specialized generators} across leaderboard entries (\cref{tab:models}). Year: first release; Doors: learned or rule-based; D3--D4: room-level rationality; Total: mean of applicable D2--D6. $^\ddagger$Reproduced; best in \textbf{bold}.}
  \label{tab:supp_models}
  \begin{tabular}{@{}llccccc@{}}
    \toprule
    Model & Year & Doors & Valid\,(\%) & D3--D4\,$\uparrow$ & D5\,$\uparrow$ & Total\,$\uparrow$ \\
    \midrule
    Graph2Plan & 2020 & Rule & 97 & 3.80 & \textbf{3.69} & \textbf{4.06} \\
    House-GAN & 2020 & -- & 99 & 3.61 & -- & 3.80 \\
    ActFloor-GAN & 2021 & Rule & 100 & 1.36 & 0.08 & 1.30 \\
    House-GAN++ & 2021 & Learned & 100 & 3.58 & 1.51 & 3.26 \\
    FLNet$^\ddagger$ & 2022 & Learned & 100 & 3.57 & 0.17 & 3.26 \\
    WallPlan & 2022 & Rule & 98 & 3.69 & 1.51 & 3.50 \\
    iPLAN & 2022 & Rule & 74 & 2.02 & 0.88 & 2.09 \\
    HouseDiffusion & 2023 & Learned & 96 & 1.94 & 1.03 & 1.83 \\
    Tell2Design & 2023 & -- & 58 & 0.21 & -- & 0.43 \\
    ChatHouseDiffusion & 2024 & -- & 76 & 3.20 & -- & 3.24 \\
    Cons2Plan$^\ddagger$ & 2024 & Learned & 98 & 1.35 & 0.07 & 1.46 \\
    DS2D & 2024 & -- & 100 & 2.49 & -- & 2.85 \\
    FP-FGNN$^\ddagger$ & 2024 & -- & 99 & 2.43 & -- & 3.07 \\
    GSDiff & 2024 & -- & 82 & 3.48 & -- & 3.52 \\
    RFP-Diffusion$^\ddagger$ & 2024 & Learned & 100 & 3.42 & 1.25 & 3.43 \\
    DiffPlanner & 2025 & Rule & 76 & 3.12 & 3.10 & 3.30 \\
    FlexPlan$^\ddagger$ & 2025 & Rule & 100 & 3.92 & 2.76 & 4.02 \\
    FloorplanSBS$^\ddagger$ & 2025 & -- & 67 & 2.56 & -- & 2.34 \\
    GFLAN$^\ddagger$ & 2025 & Learned & 40 & 1.24 & 0.52 & 1.08 \\
    CE2EPlan & 2026 & Rule & 76 & 3.13 & 3.13 & 3.32 \\
    FMLM$^\ddagger$ & 2026 & Learned & 64 & 2.37 & 1.35 & 2.22 \\
    Floor-Plan-RLVR & 2026 & Learned & 100 & 3.34 & 2.17 & 3.18 \\
    GRE-Diff$^\ddagger$ & 2026 & -- & 99 & 2.21 & -- & 3.08 \\
    HouseMind & 2026 & -- & 99 & \textbf{3.99} & -- & 3.91 \\
    HypergraphFormer & 2026 & Learned & 88 & 3.09 & 2.70 & 3.20 \\
    TLC-Plan & 2026 & -- & 95 & 3.37 & -- & 3.21 \\
    \bottomrule
  \end{tabular}
\end{table}

%% file: tables/supp_postprocess.tex
\begin{table}[t]
  \centering
  \scriptsize
  \setlength{\tabcolsep}{3.8pt}
  \caption{\textbf{Effect of removing heuristic post-processing} across the \benchPpN applicable specialized generators, averaged over leaderboard entries (0--5). $^\ddagger$Reproduced.}
  \label{tab:supp_postprocess}
  \begin{tabular}{@{}lcccccc@{}}
    \toprule
    \multirow{2}{*}{Model} & \multicolumn{3}{c}{With post-proc.} & \multicolumn{3}{c}{W/o post-proc.} \\
    \cmidrule(lr){2-4}\cmidrule(lr){5-7}
    & D2\,$\uparrow$ & D3\,$\uparrow$ & D4\,$\uparrow$ & D2\,$\uparrow$ & D3\,$\uparrow$ & D4\,$\uparrow$ \\
    \midrule
    Graph2Plan & 4.73 & 3.51 & 4.09 & 3.99 & 3.13 & 3.61 \\
    House-GAN & 4.19 & 3.44 & 3.78 & 4.34 & 3.26 & 3.78 \\
    ActFloor-GAN & 2.61 & 1.66 & 1.05 & 2.86 & 1.20 & 0.00 \\
    House-GAN++ & 4.37 & 4.09 & 3.06 & 4.67 & 3.67 & 3.75 \\
    FLNet$^\ddagger$ & 4.55 & 3.49 & 3.65 & 3.91 & 0.78 & 2.13 \\
    WallPlan & 4.41 & 3.67 & 3.71 & 4.46 & 3.73 & 4.12 \\
    ChatHouseDiffusion & 3.33 & 2.95 & 3.46 & 3.33 & 2.22 & 3.05 \\
    DiffPlanner & 3.68 & 2.95 & 3.29 & 3.20 & 2.70 & 2.72 \\
    FlexPlan$^\ddagger$ & 4.95 & 3.64 & 4.20 & 3.86 & 3.09 & 3.29 \\
    CE2EPlan & 3.73 & 2.92 & 3.34 & 3.58 & 2.57 & 2.77 \\
    GRE-Diff$^\ddagger$ & 4.81 & 2.24 & 2.18 & 4.89 & 2.46 & 2.32 \\
    HouseMind & 3.76 & 3.79 & 4.20 & 3.71 & 3.72 & 3.85 \\
    \midrule
    Mean & 4.09 & 3.19 & 3.33 & 3.90 & 2.71 & 2.95 \\
    \bottomrule
  \end{tabular}
\end{table}

%% file: tables/supp_complexity.tex
\begin{table}[t]
  \centering
  \scriptsize
  \setlength{\tabcolsep}{1.9pt}
  \caption{\textbf{Scores by task complexity and outline geometry.} Mean total (0--5), with valid output rate (\%) in parentheses.}
  \label{tab:supp_complexity}
  \begin{tabular}{@{}lccccc@{}}
    \toprule
    Family & Low & Mid & High & Orth. & Non-orth. \\
    \midrule
    Specialized generators & 3.28 (97) & 3.23 (94) & 2.57 (81) & 3.04 (91) & 2.31 (74) \\
    General image generators & 3.72 (100) & 3.80 (100) & 3.80 (100) & 3.78 (100) & 3.82 (100) \\
    General MLLMs & 4.55 (100) & 4.60 (100) & 4.48 (100) & 4.54 (100) & 4.46 (100) \\
    \bottomrule
  \end{tabular}
\end{table}

%% file: tables/supp_input.tex
\begin{table}[t]
  \centering
  \scriptsize
  \setlength{\tabcolsep}{3pt}
  \caption{\textbf{Effect of adding room information} from outline only (B2) to outline plus room information (B3). Valid: output rate (\%); Rationality: mean of D3 to the last applicable dimension. $^\ddagger$reproduced; (+area): uses room areas.}
  \label{tab:supp_input}
  \begin{tabular}{@{}lcccccc@{}}
    \toprule
    \multirow{2}{*}{Model} & \multicolumn{2}{c}{Valid} & \multicolumn{2}{c}{D1} & \multicolumn{2}{c}{Rationality} \\
    \cmidrule(lr){2-3}\cmidrule(lr){4-5}\cmidrule(lr){6-7}
    & B2 & B3 & B2 & B3 & B2 & B3 \\
    \midrule
    CE2EPlan & 90 & 61 & 2.16 & 2.37 & 3.73 & 2.69 \\
    Cons2Plan$^\ddagger$ & 99 & 98 & 1.69 & 1.97 & 0.99 & 0.93 \\
    DiffPlanner (+area) & 90 & 61 & 2.19 & 2.41 & 3.66 & 2.74 \\
    FMLM$^\ddagger$ & 93 & 48 & 2.06 & 1.19 & 2.75 & 1.31 \\
    FlexPlan$^\ddagger$ & 100 & 100 & 2.43 & 4.15 & 3.74 & 3.83 \\
    FloorplanSBS (+area)$^\ddagger$ & 67 & 67 & 1.60 & 2.40 & 2.47 & 2.65 \\
    GPT Image 2 & 100 & 100 & 1.99 & 3.03 & 3.60 & 3.64 \\
    GPT6-Astra & 100 & 100 & 1.97 & 2.94 & 4.65 & 4.68 \\
    Gemini3.8-Flash & 100 & 100 & 1.83 & 2.35 & 3.87 & 3.57 \\
    Gemini4-Argon & 100 & 100 & 2.20 & 3.53 & 4.68 & 4.60 \\
    Graph2Plan (+area) & 97 & 97 & 2.07 & 3.61 & 3.83 & 3.95 \\
    Nano Banana 2 & 100 & 100 & 1.78 & 2.61 & 3.88 & 4.13 \\
    Opus5.5 & 100 & 100 & 2.14 & 3.29 & 4.70 & 4.62 \\
    iPLAN & 53 & 96 & 1.08 & 3.45 & 1.50 & 2.04 \\
    \bottomrule
  \end{tabular}
\end{table}

%% file: tables/supp_reliability.tex
\begin{table}[t]
  \centering
  \scriptsize
  \setlength{\tabcolsep}{4pt}
  \caption{\textbf{Leaderboard reliability.} CI: median 95\% bootstrap half-width of totals. Sig.: significantly different pairs within a group. Split $\rho$: Spearman $\rho$ between disjoint 150-task halves (400 splits). Obj.\ $\rho$: Spearman $\rho$ between objective-only and full rationality.}
  \label{tab:supp_reliability}
  \begin{tabular}{@{}lccccc@{}}
    \toprule
    Leaderboard & Entries & CI\,($\pm$) & Sig.\,(\%) & Split $\rho$ & Obj.\ $\rho$ \\
    \midrule
    Board 1 & 14 & 0.07 & 96 & 0.98 & 1.00 \\
    Board 2 & 19 & 0.08 & 89 & 0.99 & 0.99 \\
    Board 3 & 22 & 0.08 & 90 & 0.87 & 0.99 \\
    \midrule
    All & 55 & 0.07 & 90 & 0.94 & 1.00 \\
    \bottomrule
  \end{tabular}
\end{table}